\documentclass[letterpaper,twocolumn,10pt]{article}
\PassOptionsToPackage{hyphens}{url}
\usepackage{usenix-2020-09}
\usepackage[margin=1.08in,includefoot,footskip=20pt]{geometry}
\usepackage{xurl}

\usepackage{amsmath,amssymb,stmaryrd}
\usepackage{booktabs}
\usepackage{array}
\usepackage{tabularx}
\usepackage{enumitem}
\usepackage{graphicx}
\usepackage{tikz}
\usetikzlibrary{arrows.meta,positioning,fit}
\usepackage[ruled,vlined]{algorithm2e}

\setlist{nosep,leftmargin=*}

\newcommand{\sys}{IsoExec}

\makeatletter
\renewcommand\paragraph{\@startsection{paragraph}{4}{\z@}%
  {0pt \@plus .2ex}{-1em}{\normalfont\normalsize\bfseries}}
\renewcommand{\@maketitle}{%
  \begingroup\centering
    {\fontsize{16}{18}\selectfont\bfseries \@title\par}
    \vspace{1em}
    \@author\par
  \endgroup
  \vspace{1.2em}}
\makeatother

\hypersetup{
  pdftitle={IsoExec: Eliminating Training-Inference Mismatch in LLM Reinforcement Learning Systems},
  pdfauthor={Alexander Jiang, Han-Ju Chen, Jia-Wei Jiang, Charlie Ruan, Shushi Hong, Sumanth Hegde, Eric Tang, Philipp Moritz, Lingxiao Ma, Tianqi Chen, Ion Stoica}}
\title{\sys{}: Eliminating Training-Inference Mismatch\\
in LLM Reinforcement Learning Systems}
\author{%
  {\large Alexander Jiang\textsuperscript{1,4,*}\quad Han-Ju Chen\textsuperscript{2,*}\quad Jia-Wei Jiang\textsuperscript{3,*}\quad Charlie Ruan\textsuperscript{1}\quad Shushi Hong\textsuperscript{4}\\[3pt]
   Sumanth Hegde\textsuperscript{5}\quad Eric Tang\textsuperscript{5}\quad Philipp Moritz\textsuperscript{5}\quad Lingxiao Ma\textsuperscript{6}\quad Tianqi Chen\textsuperscript{4}\quad Ion Stoica\textsuperscript{1}}\\[6pt]
  {\normalsize \textsuperscript{1}University of California, Berkeley\quad \textsuperscript{2}Texas A\&M University\quad \textsuperscript{3}University of Washington\\[2pt]
   \textsuperscript{4}Carnegie Mellon University\quad \textsuperscript{5}Anyscale\quad \textsuperscript{6}Tile-AI}}
\date{}

\begin{document}
\raggedbottom
\maketitle
{\renewcommand{\thefootnote}{*}\footnotetext[1]{Equal contribution.}}

\begin{abstract}
In reinforcement learning (RL) systems for large language models, the trainer
and inference engine can compute different token log-probabilities
despite identical weights, prefixes, and scoring settings. Prior work
shows that eliminating this training-inference mismatch can improve
training stability and model quality.

We present \sys{}, a deterministic execution system that produces
bitwise-identical model outputs across training and inference runtimes,
even with different execution configurations.\footnote{%
Source code: \href{https://github.com/FirstLight-org/IsoExec}%
{\nolinkurl{github.com/FirstLight-org/IsoExec}}.}
The key idea is to explicitly express a model's numerical requirements as
scheduling constraints. \sys{} partitions the model into regions.
Each region contains \emph{contracts} that specify its data types and require its
outputs to be bitwise invariant to execution choices such as batching
and sharding. Any compute schedule that meets these contracts preserves
every output bit across executions. \sys{} selects an efficient schedule
for the target hardware and workload,
leaving \emph{numerics-neutral} choices such as placement and pipelining
free to each runtime.

We implement \sys{} as a model library that enforces each region's
contracts through a verified schedule shared by training and inference.
We integrate \sys{} into the RL frameworks SkyRL, veRL, and Slime.
On Qwen3.5, Qwen3.8, DeepSeek-V4.1-Flash, and GLM-5.3-Flash, \sys{}
achieves zero mismatch with end-to-end throughput comparable to that of
native implementations.
With a shared numerical schedule, \sys{} also produces bitwise-identical
log-probabilities for BF16 models across NVIDIA Hopper and Blackwell GPUs.
\end{abstract}

\section{Introduction}
\label{sec:intro}

\definecolor{ieBndD}{RGB}{92,132,200}   %
\definecolor{ieBndF}{RGB}{219,231,250}
\definecolor{ieAxD}{RGB}{118,80,168}    %
\definecolor{ieAxF}{RGB}{237,229,243}
\definecolor{ieIntD}{RGB}{108,163,88}   %
\definecolor{ieIntF}{RGB}{214,232,206}
\definecolor{ieGpuD}{RGB}{200,160,40}   %
\definecolor{ieGpuF}{RGB}{255,246,221}
\definecolor{ieGpuL}{RGB}{231,216,166}
\definecolor{ieXfer}{RGB}{181,62,56}    %
\tikzset{
 ie/.style={font=\footnotesize,>={Stealth[length=1.7mm,width=1.3mm]},
   line width=.5pt},
 ie arr/.style={->,line width=.5pt},
 ie thk/.style={->,line width=.9pt},
 ie op/.style={draw,fill=white,rounded corners=2pt,inner sep=2pt,
   minimum width=6mm,minimum height=4mm},
 ie ghost/.style={ie op,dashed,draw=black!50,text=black!50},
 ie bval/.style={draw=ieBndD,fill=ieBndF,rounded corners=1pt,inner sep=2pt,
   align=center},
 ie ival/.style={draw=ieIntD,fill=ieIntF,rounded corners=1pt,inner sep=1.8pt},
 ie pill/.style={draw=ieIntD,fill=ieIntF,rounded corners=.85mm,inner sep=0pt,
   minimum width=3mm,minimum height=1.7mm},
 ie vs/.style={font=\scriptsize\bfseries\itshape,inner sep=1.5pt},
 ie nbr/.style={draw=black!45,fill=black!5,rounded corners=1.5pt,
   align=center,font=\footnotesize\bfseries,text=black!60,inner sep=3pt,
   minimum height=9mm},
 ie region/.style={draw=black!50,fill=black!5,rounded corners=4pt,
   line width=.9pt},
 ie sched/.style={draw,dashed,fill=white,rounded corners=3pt},
 ie axes/.style={draw=ieAxD,fill=ieAxF,rounded corners=2pt,align=center,
   inner sep=3pt},
 ie clamp/.style={draw=ieAxD,line width=.9pt},
 ie con/.style={draw=ieAxD,dashed,line width=.6pt},
 ie axtext/.style={text=ieAxD,font=\scriptsize\itshape},
 ie spec/.style={draw=black!50,fill=black!5,rounded corners=2pt,
   line width=.8pt,align=center,inner sep=3pt},
 ie run/.style={draw=ieGpuD,fill=ieGpuF,rounded corners=2pt},
 ie ker/.style={draw,fill=orange!8,rounded corners=2pt,inner sep=3pt,
   font=\small},
 ie gpu/.style={draw=ieGpuD,dashed,fill=ieGpuF,line width=.6pt},
 ie call/.style={draw=ieGpuD,dashed,fill=ieGpuF,line width=.6pt,
   rounded corners=1.5pt},
 ie xfer/.style={rectangle,rotate=45,draw=ieXfer,fill=ieXfer,inner sep=0pt,
   minimum size=1.7mm},
 ie tnode/.style={ie op,minimum width=8.5mm,minimum height=4.2mm},
 ie tin/.style={ie bval,minimum width=5.6mm,minimum height=4.2mm},
 ie grey/.style={draw=black!28,fill=black!5,text=black!50},
 ie twin/.style={ie tnode/.append style={ie grey},
   ie tin/.append style={ie grey},ie ival/.append style={ie grey},
   ie arr/.append style={draw=black!28}},
}

\def\ieRowA{1.98}\def\ieRowB{1.32}\def\ieRowC{.66}\def\ieRowD{0}
\def\ieColK{.4}\def\ieColC{1.42}\def\ieColP{3.05}\def\ieColS{4.67}\def\ieColR{5.72}

\def\ieT#1#2{\ifnum#1=1 #2\else\phantom{#2}\fi}
\def\ieTree#1{%
 \pgfmathsetmacro\ieColPv{\ieColC+.8}%
 \pgfmathsetmacro\ieColSv{\ieColP+.8}%
 \foreach \g/\y in {0/\ieRowA,1/\ieRowB,2/\ieRowC,3/\ieRowD}{%
  \node[ie tin] (k\g) at (\ieColK,\y) {\ieT{#1}{$K_{\g}$}};
  \node[ie tnode] (c\g) at (\ieColC,\y) {\ieT{#1}{reduce}};
  \node[ie ival] (p\g) at (\ieColPv,\y) {\ieT{#1}{$p_{\g}$}};
  \draw[ie arr] (k\g) -- (c\g);
  \draw[ie arr,-] (c\g) -- (p\g);}
 \node[ie tnode] (a01) at (\ieColP,\ieRowA) {\ieT{#1}{add32}};
 \node[ie tnode] (a23) at (\ieColP,\ieRowC) {\ieT{#1}{add32}};
 \node[ie ival] (s01) at (\ieColSv,\ieRowA) {\ieT{#1}{$s_{01}$}};
 \node[ie ival] (s23) at (\ieColSv,\ieRowC) {\ieT{#1}{$s_{23}$}};
 \node[ie tnode] (root) at (\ieColS,\ieRowA) {\ieT{#1}{add32}};
 \node[ie tnode] (rn) at (\ieColR,\ieRowA) {\ieT{#1}{round}};
 \coordinate (b1) at (\ieColP,\ieRowB);
 \coordinate (b3) at (\ieColP,\ieRowD);
 \coordinate (b23) at (\ieColS,\ieRowC);
 \draw[ie arr] (p0) -- (a01);
 \draw[ie arr] (p1) -- (b1) -- (a01);
 \draw[ie arr] (p2) -- (a23);
 \draw[ie arr] (p3) -- (b3) -- (a23);
 \draw[ie arr,-] (a01) -- (s01);
 \draw[ie arr] (s01) -- (root);
 \draw[ie arr,-] (a23) -- (s23);
 \draw[ie arr] (s23) -- (b23) -- (root);
 \draw[ie arr] (root) -- (rn);}

\def\ieGpuBox#1#2#3#4{%
 \draw[ie gpu] (-.92,#2) rectangle (#1,#3);
 \draw[draw=ieGpuD,fill=ieGpuL,line width=.6pt] (-.92,#2) rectangle (-.06,#3);
 \node[font=\scriptsize\bfseries,text=black!70,inner sep=0pt]
   at (-.49,{(#2+#3)/2}) {#4};}

\tikzset{ie sval/.style={ie ival,draw=ieXfer,fill=white,line width=.9pt}}
\def\ieCallRow#1#2#3#4{%
 \node[ie op,minimum width=7.6mm] (m) at (2.83,#1) {$p{-}1$};
 \node[ie op,minimum width=7.6mm] (q) at (4.4,#1) {$p$};
 \node[ie op,minimum width=7.6mm] (n) at (5.98,#1) {$p{+}1$};
 \node[ie op,minimum width=7.6mm] (o) at (7.56,#1) {$p{+}2$};
 \ifnum#2=1 \node[ie sval] (s1) at (3.615,#1) {$S$};
 \else \node[ie ival] (s1) at (3.615,#1) {$S$};\fi
 \ifnum#3=1 \node[ie sval] (s2) at (5.19,#1) {$S$};
 \else \node[ie ival] (s2) at (5.19,#1) {$S$};\fi
 \ifnum#4=1 \node[ie sval] (s3) at (6.77,#1) {$S$};
 \else \node[ie ival] (s3) at (6.77,#1) {$S$};\fi
 \draw[ie arr,-] (m) -- (s1); \draw[ie arr] (s1) -- (q);
 \draw[ie arr,-] (q) -- (s2); \draw[ie arr] (s2) -- (n);
 \draw[ie arr,-] (n) -- (s3); \draw[ie arr] (s3) -- (o);}
\def\ieCalls{%
 \foreach \y/\t/\s in {1.7/Full sequence/one call,.85/Chunked prefill/two
   calls,0/Decode/one call per token}
  \node[anchor=east,align=right,inner sep=0pt] at (1.98,\y)
    {\textbf{\t}\\[-2.5pt]{\itshape\s}};
 \draw[ie call] (2.2,1.41) rectangle (8.2,1.99);
 \draw[ie call] (2.2,.56) rectangle (4.87,1.14);
 \draw[ie call] (5.51,.56) rectangle (8.2,1.14);
 \draw[ie call] (2.2,-.29) rectangle (3.3,.29);
 \draw[ie call] (3.93,-.29) rectangle (4.87,.29);
 \draw[ie call] (5.51,-.29) rectangle (6.45,.29);
 \draw[ie call] (7.09,-.29) rectangle (8.2,.29);
 \ieCallRow{1.7}{0}{0}{0}\ieCallRow{.85}{0}{1}{0}\ieCallRow{0}{1}{1}{1}}

\colorlet{ieSpecD}{ieAxD}\colorlet{ieSpecF}{ieAxF}
\definecolor{ieFixD}{RGB}{24,134,142}   %
\definecolor{ieFixF}{RGB}{216,240,240}
\colorlet{ieCtxD}{black!35}\colorlet{ieCtxF}{black!4}
\colorlet{ieFreeD}{black!50}
\definecolor{iePolD}{RGB}{51,65,85}
\tikzset{
 ie free/.style={draw=ieFreeD,dashed,fill=white,line width=.6pt,
   rounded corners=1.5pt},
}

\usetikzlibrary{decorations.pathreplacing,arrows.meta}
\begin{figure*}[t]
\centering
\resizebox{\linewidth}{!}{%
\begin{tikzpicture}[ie,x=1cm,y=1cm,
  ov hd/.style={font=\footnotesize\bfseries,anchor=west,inner sep=0pt},
  ov tag/.style={font=\scriptsize\itshape,text=black!55,anchor=east,
    inner sep=0pt},
  ov rule/.style={draw=black!22,line width=.4pt},
  ov reg/.style={draw=ieCtxD,fill=ieCtxF,rounded corners=2pt,line width=.6pt},
  ov regpop/.style={draw=ieSpecD,fill=ieSpecF,rounded corners=2pt,
    line width=1.4pt},
  ov name/.style={font=\scriptsize,text=black!65,inner sep=0pt},
  ov chip/.style={draw=black!30,fill=white,rounded corners=.8pt,
    font=\tiny,text=black!60,inner sep=1.2pt,minimum height=3mm},
  ov arr/.style={->,draw=black!40,line width=.5pt},
  ov lab/.style={font=\scriptsize\bfseries\itshape,anchor=west,inner sep=0pt},
  ov flow/.style={font=\scriptsize\itshape,inner sep=1.2pt},
  ov in/.style={draw=ieCtxD,fill=ieCtxF,rounded corners=1.5pt,
    font=\scriptsize,text=black!60,inner sep=2.5pt,align=center},
  ov pol/.style={draw=iePolD,fill=iePolD!7,rounded corners=2pt,
    line width=1pt,font=\scriptsize,align=center,inner sep=3pt},
  ov chk/.style={draw=black!70,fill=white,rounded corners=2pt,
    line width=1.2pt,font=\scriptsize,align=center,inner sep=3pt},
  ov bad/.style={draw=ieXfer,fill=ieXfer!7,rounded corners=1.5pt,
    line width=.7pt,font=\scriptsize,inner sep=0pt,minimum height=4mm},
  ov tile/.style={draw=ieFixD,fill=ieFixF,rounded corners=1.5pt,
    line width=.9pt,font=\scriptsize,inner sep=0pt,minimum height=5mm},
  ov merge/.style={draw=ieFixD,fill=white,rounded corners=1.5pt,
    line width=.9pt,font=\scriptsize,inner sep=0pt,minimum height=4.2mm},
  ov dev/.style={ie free,font=\scriptsize\bfseries,text=black!55,
    inner sep=0pt,minimum height=3.5mm},
  ov lvl/.style={font=\scriptsize,text=black!60,anchor=east,inner sep=0pt,
    align=right},
  ov badge/.style={fill=ieFixD,text=white,font=\scriptsize\bfseries,
    rounded corners=2mm,inner xsep=6pt,inner ysep=2.5pt}]

 \node[ov hd] at (0,0) {(a)\ \ Abstraction (\S\ref*{sec:regions}): a model
   as regions};
 \node[ov hd,text=ieSpecD] at (11.05,0) {Region: tensor expressions and
   contracts};

 \foreach \n/\a/\b/\t in {an1/.05/1.3/Add+Norm,qkv/1.43/2.58/QKV proj.,
   att/2.71/4.46/Attention,an2/6.22/7.47/Add+Norm,moe/7.6/9.45/MoE,
   an3/9.58/10.83/Add+Norm}{
  \draw[ov reg] (\a,-1.75) rectangle (\b,-.6);
  \coordinate (\n w) at (\a,-1.17); \coordinate (\n e) at (\b,-1.17);
  \node[ov name] at ({(\a+\b)/2},-.82) {\t};}
 \draw[ov regpop] (4.59,-1.75) rectangle (6.09,-.6);
 \coordinate (outw) at (4.59,-1.17); \coordinate (oute) at (6.09,-1.17);
 \node[ov name,font=\scriptsize\bfseries,text=ieSpecD] at (5.34,-.82)
   {Output proj.};
 \foreach \x in {.675,6.845,10.205}{
  \node[ov chip,anchor=east] at (\x-.03,-1.35) {add};
  \node[ov chip,anchor=west] at (\x+.03,-1.35) {norm};}
 \node[ov chip] at (2.005,-1.35) {linear};
 \node[ov chip,draw=ieSpecD,text=ieSpecD] at (5.34,-1.35) {linear};
 \node[ov chip] (sm) at (3.585,-1.35) {softmax};
 \node[ov chip,anchor=east] at ([xshift=-.6mm]sm.west) {$qk^{\top}$};
 \node[ov chip,anchor=west] at ([xshift=.6mm]sm.east) {$pv$};
 \node[ov chip] (tk) at (8.525,-1.35) {top-$k$};
 \node[ov chip,anchor=east] at ([xshift=-.6mm]tk.west) {router};
 \node[ov chip,anchor=west] at ([xshift=.6mm]tk.east) {experts};
 \foreach \a/\b in {an1/qkv,qkv/att,att/out,out/an2,an2/moe,moe/an3}
  \draw[ov arr] (\a e) -- (\b w);
 \draw[ov arr,rounded corners=2pt] (.675,-.6) -- (.675,-.38) --
   node[font=\tiny,text=black!50,above,inner sep=1pt,pos=.15] {residual}
   (6.845,-.38) -- (6.845,-.6);
 \draw[ov arr,rounded corners=2pt] (6.845,-.38) -- (10.205,-.38) --
   (10.205,-.6);

 \draw[draw=ieSpecD,fill=ieSpecF!35,rounded corners=3pt,line width=1.1pt]
   (11.05,-.3) rectangle (17.75,-2.42);
 \draw[->,draw=ieSpecD,line width=.8pt,rounded corners=3pt]
   (5.34,-1.75) -- (5.34,-2.2) -- (11.03,-2.2);
 \node[ov hd] at (11.22,-.58) {(b)\ \ The {\color{ieSpecD}output-projection}
   region};
 \node[ov lab] at (11.22,-1.0) {Expression};
 \node[anchor=west,inner sep=0pt,font=\scriptsize] at (13.05,-1.0)
   {$y[m,n]=\textstyle\sum_{k<K} X[m,k]\,W[n,k]$};
 \node[anchor=east,inner sep=0pt,font=\tiny,text=black!55,align=left]
   at (17.58,-.98) {$m$ row (token)\\[-1pt] $n$ output feature\\[-1pt] $k$ input feature};
 \node[ov lab] at (11.22,-1.4) {\texttt{dtype} contracts};
 \node[anchor=west,inner sep=0pt,font=\scriptsize] at (13.05,-1.4)
   {$X,W,y$ in BF16, FP32 accumulation over $k$};
 \node[ov lab] at (11.22,-1.8) {Axis contracts};
 \node[ie axes,anchor=west,font=\scriptsize,inner sep=1.4pt]
   (ci) at (13.05,-1.8) {\texttt{independent($m$)}};
 \node[anchor=west,inner sep=0pt,font=\scriptsize] at ([xshift=1.5mm]ci.east)
   {any batching of rows};
 \node[ie axes,anchor=west,font=\scriptsize,inner sep=1.4pt]
   (cd) at (13.05,-2.17) {\texttt{divisible($k$)}};
 \node[anchor=west,inner sep=0pt,font=\scriptsize] at ([xshift=1.5mm]cd.east)
   {any TP split of $k$};

 \tikzset{ov brace/.style={decorate,decoration={brace,amplitude=3pt},
   line width=.8pt}}
 \draw[ov rule] (0,-2.62) -- (17.75,-2.62);
 \draw[ov rule] (13.5,-2.74) -- (13.5,-8.239999999999998);
 \node[ov hd] at (0,-2.92) {(c)\ \ Mechanism (\S\ref*{sec:schedules}): a
   numerics-constrained compute schedule};
 \node[ov hd] at (13.7,-2.92) {(d)\ \ Policy (\S\ref*{sec:policy})};

 \node[ov chk,text width=8.6cm,align=center,minimum height=6mm] (chk) at (8.15,-3.48)
   {\textbf{Checker} (formal verifier): proves, without running a candidate,\\
   that it meets the contracts in every execution (every TP\,$\le 4$)};
 \draw[->,draw=ieSpecD,line width=1.1pt] (11.3,-2.42) --
   node[ov flow,right,text=ieSpecD,pos=.4] {expression, contracts}
   (11.3,0 |- chk.north);

 \node[anchor=west,inner sep=0pt,font=\scriptsize] at (.05,-4.12)
   {One output $y[m,n]=\sum_k X[m,k]\,W[n,k]$; every row $m$ runs the same
   tree, and rows are batched freely.};
 \node[anchor=east,inner sep=0pt,font=\scriptsize] at (4.1,-4.55)
   {its $k$-terms, in four fixed tiles:};
 \foreach \g in {0,1,2,3}
  \node[draw=ieFixD,fill=ieFixF,rounded corners=1pt,line width=.8pt,
    font=\scriptsize,minimum height=3.4mm,minimum width=1.15cm,inner sep=0pt]
    at (4.8+1.2*\g,-4.55) {$K_\g$};
 \draw[draw=black!20,line width=.4pt] (6.65,-4.85) -- (6.65,-8.139999999999999);
 \node[anchor=west,inner sep=0pt,font=\scriptsize\bfseries,text=ieFixD]
   at (.05,-5.02) {Admitted\ \ $\checkmark$};
 \node[anchor=west,inner sep=0pt,font=\scriptsize\itshape,text=black!60]
   at (1.4,-5.02) {a partial sum per tile};
 \node[anchor=west,inner sep=0pt,font=\scriptsize\bfseries,text=ieXfer]
   at (6.9,-5.02) {Rejected\ \ $\boldsymbol{\times}$};
 \node[anchor=west,inner sep=0pt,font=\scriptsize\itshape,text=black!60]
   at (8.15,-5.02) {one running sum per device};
 \node[font=\scriptsize,inner sep=0pt] at (1.6,-5.3) {TP\,2 (trainer)};
 \draw[ie free] (0.12000000000000001,-5.62) rectangle (1.58,-6.77);
 \node[anchor=south west,font=\tiny,text=ieFreeD,inner sep=.5pt] at (0.12000000000000001,-5.62) {Device 0};
 \draw[ie free] (1.62,-5.62) rectangle (3.08,-6.77);
 \node[anchor=south west,font=\tiny,text=ieFreeD,inner sep=.5pt] at (1.62,-5.62) {Device 1};
 \node[draw=ieFixD,fill=ieFixF,rounded corners=1pt,line width=.8pt,font=\scriptsize,minimum height=3.4mm,inner sep=0pt,minimum width=.6cm] (L0) at (0.475,-5.92) {$K_0$};
 \node[draw=ieFixD,fill=ieFixF,rounded corners=1pt,line width=.8pt,font=\scriptsize,minimum height=3.4mm,inner sep=0pt,minimum width=.6cm] (L1) at (1.225,-5.92) {$K_1$};
 \node[draw=ieFixD,fill=ieFixF,rounded corners=1pt,line width=.8pt,font=\scriptsize,minimum height=3.4mm,inner sep=0pt,minimum width=.6cm] (L2) at (1.975,-5.92) {$K_2$};
 \node[draw=ieFixD,fill=ieFixF,rounded corners=1pt,line width=.8pt,font=\scriptsize,minimum height=3.4mm,inner sep=0pt,minimum width=.6cm] (L3) at (2.725,-5.92) {$K_3$};
 \node[draw=ieFixD,fill=white,rounded corners=1pt,line width=.8pt,font=\scriptsize,minimum height=3.4mm,inner sep=1pt] (S0) at (0.8500000000000001,-6.5) {$s_{01}$};
 \draw[-{Stealth[length=1.4mm]},draw=ieFixD,line width=.7pt] (L0) -- node[font=\tiny,inner sep=1pt,pos=.4,left] {$p_0$} (S0);
 \draw[-{Stealth[length=1.4mm]},draw=ieFixD,line width=.7pt] (L1) -- node[font=\tiny,inner sep=1pt,pos=.4,right] {$p_1$} (S0);
 \node[draw=ieFixD,fill=white,rounded corners=1pt,line width=.8pt,font=\scriptsize,minimum height=3.4mm,inner sep=1pt] (S1) at (2.35,-6.5) {$s_{23}$};
 \draw[-{Stealth[length=1.4mm]},draw=ieFixD,line width=.7pt] (L2) -- node[font=\tiny,inner sep=1pt,pos=.4,left] {$p_2$} (S1);
 \draw[-{Stealth[length=1.4mm]},draw=ieFixD,line width=.7pt] (L3) -- node[font=\tiny,inner sep=1pt,pos=.4,right] {$p_3$} (S1);
 \node[draw=ieFixD,fill=white,rounded corners=1pt,line width=.8pt,font=\scriptsize,minimum height=3.4mm,inner sep=1pt] (R) at (1.6,-7.02) {add32};
 \draw[-{Stealth[length=1.4mm]},draw=ieFixD,line width=.7pt] (S0) -- (R); \draw[-{Stealth[length=1.4mm]},draw=ieFixD,line width=.7pt] (S1) -- (R);
 \node[draw=ieFixD,fill=white,rounded corners=1pt,line width=.8pt,font=\scriptsize,minimum height=3.4mm,inner sep=1pt,fill=ieFixF] (Y) at (1.6,-7.56) {BF16 $y[m,n]$};
 \draw[-{Stealth[length=1.4mm]},draw=ieFixD,line width=.7pt] (R) -- node[right,font=\tiny,inner sep=2pt] {round} (Y);
 \node[font=\scriptsize,inner sep=0pt] at (4.85,-5.3) {TP\,4 (engine)};
 \draw[ie free] (3.4,-5.62) rectangle (4.05,-6.16);
 \node[anchor=south west,font=\tiny,text=ieFreeD,inner sep=.5pt] at (3.4,-5.62) {D0};
 \draw[ie free] (4.15,-5.62) rectangle (4.800000000000001,-6.16);
 \node[anchor=south west,font=\tiny,text=ieFreeD,inner sep=.5pt] at (4.15,-5.62) {D1};
 \draw[ie free] (4.9,-5.62) rectangle (5.550000000000001,-6.16);
 \node[anchor=south west,font=\tiny,text=ieFreeD,inner sep=.5pt] at (4.9,-5.62) {D2};
 \draw[ie free] (5.65,-5.62) rectangle (6.300000000000001,-6.16);
 \node[anchor=south west,font=\tiny,text=ieFreeD,inner sep=.5pt] at (5.65,-5.62) {D3};
 \node[draw=ieFixD,fill=ieFixF,rounded corners=1pt,line width=.8pt,font=\scriptsize,minimum height=3.4mm,inner sep=0pt,minimum width=.6cm] (L0) at (3.725,-5.92) {$K_0$};
 \node[draw=ieFixD,fill=ieFixF,rounded corners=1pt,line width=.8pt,font=\scriptsize,minimum height=3.4mm,inner sep=0pt,minimum width=.6cm] (L1) at (4.475,-5.92) {$K_1$};
 \node[draw=ieFixD,fill=ieFixF,rounded corners=1pt,line width=.8pt,font=\scriptsize,minimum height=3.4mm,inner sep=0pt,minimum width=.6cm] (L2) at (5.225,-5.92) {$K_2$};
 \node[draw=ieFixD,fill=ieFixF,rounded corners=1pt,line width=.8pt,font=\scriptsize,minimum height=3.4mm,inner sep=0pt,minimum width=.6cm] (L3) at (5.975,-5.92) {$K_3$};
 \node[draw=ieFixD,fill=white,rounded corners=1pt,line width=.8pt,font=\scriptsize,minimum height=3.4mm,inner sep=1pt] (S0) at (4.1,-6.5) {$s_{01}$};
 \draw[-{Stealth[length=1.4mm]},draw=ieFixD,line width=.7pt] (L0) -- node[font=\tiny,inner sep=1pt,pos=.4,left] {$p_0$} (S0);
 \draw[-{Stealth[length=1.4mm]},draw=ieFixD,line width=.7pt] (L1) -- node[font=\tiny,inner sep=1pt,pos=.4,right] {$p_1$} (S0);
 \node[draw=ieFixD,fill=white,rounded corners=1pt,line width=.8pt,font=\scriptsize,minimum height=3.4mm,inner sep=1pt] (S1) at (5.6,-6.5) {$s_{23}$};
 \draw[-{Stealth[length=1.4mm]},draw=ieFixD,line width=.7pt] (L2) -- node[font=\tiny,inner sep=1pt,pos=.4,left] {$p_2$} (S1);
 \draw[-{Stealth[length=1.4mm]},draw=ieFixD,line width=.7pt] (L3) -- node[font=\tiny,inner sep=1pt,pos=.4,right] {$p_3$} (S1);
 \node[draw=ieFixD,fill=white,rounded corners=1pt,line width=.8pt,font=\scriptsize,minimum height=3.4mm,inner sep=1pt] (R) at (4.85,-7.02) {add32};
 \draw[-{Stealth[length=1.4mm]},draw=ieFixD,line width=.7pt] (S0) -- (R); \draw[-{Stealth[length=1.4mm]},draw=ieFixD,line width=.7pt] (S1) -- (R);
 \node[draw=ieFixD,fill=white,rounded corners=1pt,line width=.8pt,font=\scriptsize,minimum height=3.4mm,inner sep=1pt,fill=ieFixF] (Y) at (4.85,-7.56) {BF16 $y[m,n]$};
 \draw[-{Stealth[length=1.4mm]},draw=ieFixD,line width=.7pt] (R) -- node[right,font=\tiny,inner sep=2pt] {round} (Y);
 \node[font=\scriptsize,inner sep=0pt] at (8.45,-5.3) {TP\,2 (trainer)};
 \draw[ie free] (6.97,-5.62) rectangle (8.43,-6.77);
 \node[anchor=south west,font=\tiny,text=ieFreeD,inner sep=.5pt] at (6.97,-5.62) {Device 0};
 \draw[ie free] (8.47,-5.62) rectangle (9.93,-6.77);
 \node[anchor=south west,font=\tiny,text=ieFreeD,inner sep=.5pt] at (8.47,-5.62) {Device 1};
 \node[draw=ieXfer,fill=ieXfer!7,rounded corners=1pt,line width=.8pt,font=\scriptsize,minimum height=3.4mm,inner sep=0pt,minimum width=.46cm] (L0) at (7.325,-5.92) {$K_0$};
 \node[draw=ieXfer,fill=ieXfer!7,rounded corners=1pt,line width=.8pt,font=\scriptsize,minimum height=3.4mm,inner sep=0pt,minimum width=.46cm] (L1) at (8.075,-5.92) {$K_1$};
 \node[draw=ieXfer,fill=ieXfer!7,rounded corners=1pt,line width=.8pt,font=\scriptsize,minimum height=3.4mm,inner sep=0pt,minimum width=.46cm] (L2) at (8.825,-5.92) {$K_2$};
 \node[draw=ieXfer,fill=ieXfer!7,rounded corners=1pt,line width=.8pt,font=\scriptsize,minimum height=3.4mm,inner sep=0pt,minimum width=.46cm] (L3) at (9.575,-5.92) {$K_3$};
 \node[draw=ieXfer,fill=white,rounded corners=1pt,line width=.8pt,font=\scriptsize,minimum height=3.4mm,inner sep=1pt] (S0) at (7.699999999999999,-6.5) {$s'_{01}$};
 \draw[-{Stealth[length=1.4mm]},draw=ieXfer,line width=.7pt] (L0.east) -- (L1.west);
 \draw[-{Stealth[length=1.4mm]},draw=ieXfer,line width=.7pt] (L1) -- (S0);
 \node[draw=ieXfer,fill=white,rounded corners=1pt,line width=.8pt,font=\scriptsize,minimum height=3.4mm,inner sep=1pt] (S1) at (9.2,-6.5) {$s'_{23}$};
 \draw[-{Stealth[length=1.4mm]},draw=ieXfer,line width=.7pt] (L2.east) -- (L3.west);
 \draw[-{Stealth[length=1.4mm]},draw=ieXfer,line width=.7pt] (L3) -- (S1);
 \draw[draw=ieXfer,line width=1pt,densely dashed] (7.699999999999999,-5.7) -- (7.699999999999999,-6.14);
 \node[draw=ieXfer,fill=white,rounded corners=1pt,line width=.8pt,font=\scriptsize,minimum height=3.4mm,inner sep=1pt] (R) at (8.45,-7.02) {add32};
 \draw[-{Stealth[length=1.4mm]},draw=ieXfer,line width=.7pt] (S0) -- (R); \draw[-{Stealth[length=1.4mm]},draw=ieXfer,line width=.7pt] (S1) -- (R);
 \node[draw=ieXfer,fill=white,rounded corners=1pt,line width=.8pt,font=\scriptsize,minimum height=3.4mm,inner sep=1pt,fill=ieXfer!7] (Y) at (8.45,-7.56) {BF16 $y'[m,n]$};
 \draw[-{Stealth[length=1.4mm]},draw=ieXfer,line width=.7pt] (R) -- node[right,font=\tiny,inner sep=2pt] {round} (Y);
 \node[font=\scriptsize,inner sep=0pt] at (11.7,-5.3) {TP\,4 (engine)};
 \draw[ie free] (10.25,-5.62) rectangle (10.9,-6.16);
 \node[anchor=south west,font=\tiny,text=ieFreeD,inner sep=.5pt] at (10.25,-5.62) {D0};
 \draw[ie free] (11.0,-5.62) rectangle (11.65,-6.16);
 \node[anchor=south west,font=\tiny,text=ieFreeD,inner sep=.5pt] at (11.0,-5.62) {D1};
 \draw[ie free] (11.75,-5.62) rectangle (12.4,-6.16);
 \node[anchor=south west,font=\tiny,text=ieFreeD,inner sep=.5pt] at (11.75,-5.62) {D2};
 \draw[ie free] (12.5,-5.62) rectangle (13.15,-6.16);
 \node[anchor=south west,font=\tiny,text=ieFreeD,inner sep=.5pt] at (12.5,-5.62) {D3};
 \node[draw=ieXfer,fill=ieXfer!7,rounded corners=1pt,line width=.8pt,font=\scriptsize,minimum height=3.4mm,inner sep=0pt,minimum width=.6cm] (L0) at (10.575,-5.92) {$K_0$};
 \node[draw=ieXfer,fill=ieXfer!7,rounded corners=1pt,line width=.8pt,font=\scriptsize,minimum height=3.4mm,inner sep=0pt,minimum width=.6cm] (L1) at (11.325,-5.92) {$K_1$};
 \node[draw=ieXfer,fill=ieXfer!7,rounded corners=1pt,line width=.8pt,font=\scriptsize,minimum height=3.4mm,inner sep=0pt,minimum width=.6cm] (L2) at (12.075,-5.92) {$K_2$};
 \node[draw=ieXfer,fill=ieXfer!7,rounded corners=1pt,line width=.8pt,font=\scriptsize,minimum height=3.4mm,inner sep=0pt,minimum width=.6cm] (L3) at (12.825,-5.92) {$K_3$};
 \node[draw=ieXfer,fill=white,rounded corners=1pt,line width=.8pt,font=\scriptsize,minimum height=3.4mm,inner sep=1pt] (S0) at (10.95,-6.5) {$s_{01}$};
 \draw[-{Stealth[length=1.4mm]},draw=ieXfer,line width=.7pt] (L0) -- node[font=\tiny,inner sep=1pt,pos=.4,left] {$p_0$} (S0);
 \draw[-{Stealth[length=1.4mm]},draw=ieXfer,line width=.7pt] (L1) -- node[font=\tiny,inner sep=1pt,pos=.4,right] {$p_1$} (S0);
 \node[draw=ieXfer,fill=white,rounded corners=1pt,line width=.8pt,font=\scriptsize,minimum height=3.4mm,inner sep=1pt] (S1) at (12.45,-6.5) {$s_{23}$};
 \draw[-{Stealth[length=1.4mm]},draw=ieXfer,line width=.7pt] (L2) -- node[font=\tiny,inner sep=1pt,pos=.4,left] {$p_2$} (S1);
 \draw[-{Stealth[length=1.4mm]},draw=ieXfer,line width=.7pt] (L3) -- node[font=\tiny,inner sep=1pt,pos=.4,right] {$p_3$} (S1);
 \node[draw=ieXfer,fill=white,rounded corners=1pt,line width=.8pt,font=\scriptsize,minimum height=3.4mm,inner sep=1pt] (R) at (11.7,-7.02) {add32};
 \draw[-{Stealth[length=1.4mm]},draw=ieXfer,line width=.7pt] (S0) -- (R); \draw[-{Stealth[length=1.4mm]},draw=ieXfer,line width=.7pt] (S1) -- (R);
 \node[draw=ieXfer,fill=white,rounded corners=1pt,line width=.8pt,font=\scriptsize,minimum height=3.4mm,inner sep=1pt,fill=ieXfer!7] (Y) at (11.7,-7.56) {BF16 $y[m,n]$};
 \draw[-{Stealth[length=1.4mm]},draw=ieXfer,line width=.7pt] (R) -- node[right,font=\tiny,inner sep=2pt] {round} (Y);
 \node[font=\small\bfseries,text=ieFixD] at (3.225,-7.56) {$=$};
 \node[font=\small\bfseries,text=ieXfer] at (10.075,-7.56) {$\neq$};
 \node[ov badge] at (3.225,-8.04) {Same tree at TP\,2 and TP\,4: same bits};
 \node[ov badge,fill=ieXfer] at (10.075,-8.04) {TP\,2 sums across the TP\,4 cut: violates \texttt{divisible($k$)}};

 \node[ov pol,minimum width=3.4cm] (pol) at (15.75,-3.62)
   {\textbf{\color{iePolD}Policy}: proposes candidates,\\ measures admitted
   ones,\\ keeps the fastest};
 \draw[ie arr] ([yshift=1.3mm]chk.east) -- ([yshift=1.3mm]chk.east -| pol.west);
 \draw[ie arr] ([yshift=-1.3mm]chk.east -| pol.west) -- ([yshift=-1.3mm]chk.east);
 \node[ov flow,anchor=south,font=\tiny\itshape] at (13.15,-3.4) {candidate};
 \node[ov flow,anchor=north,font=\tiny\itshape] at (13.15,-3.58) {verdict};
 \node[ov in,minimum width=3.4cm] (inp) at (15.75,-4.75) {target hardware,
   declared domain\\ (e.g., TP\,$\le 4$), workloads};
 \draw[ie arr,draw=black!55,line width=.7pt] (inp) -- (pol);
 \foreach \y/\s/\t in {-5.55/1/{abstraction (expression, contracts)},
   -5.9/2/{fixed, numerics-affecting},-6.25/3/{free, numerics-neutral},
   -6.6/4/{rejected by the checker}}{
  \ifcase\s\or
   \draw[draw=ieSpecD,fill=ieSpecF,line width=.8pt,rounded corners=1pt]
     (13.75,\y-.12) rectangle (14.25,\y+.12);
  \or
   \draw[draw=ieFixD,fill=ieFixF,line width=.9pt,rounded corners=1pt]
     (13.75,\y-.12) rectangle (14.25,\y+.12);
  \or
   \draw[ie free] (13.75,\y-.12) rectangle (14.25,\y+.12);
  \or
   \draw[draw=ieXfer,fill=ieXfer!7,line width=.7pt,rounded corners=1pt]
     (13.75,\y-.12) rectangle (14.25,\y+.12);
  \fi
  \node[anchor=west,inner sep=0pt,font=\scriptsize] at (14.4,\y) {\t};}
\end{tikzpicture}}
\setlength{\abovecaptionskip}{4pt}%
\caption{Overview of \sys{} on an example. (a) A model block as regions.
(b) The output-projection region and its
contracts. (c) The checker, a formal verifier, proves whether a candidate
schedule meets the contracts at every TP degree up to 4, shown for one output $y[m,n]$ whose
$k$-terms are cut into four tiles. The admitted schedule keeps a partial
sum per tile and merges them by the same tree at TP~2 and TP~4; only the
placement on devices differs, so the bits agree. The rejected one
carries one running sum through each device's tiles: at TP~2 it sums
across the cut that TP~4 makes between $K_0$ and $K_1$, so the two round
different sums.
(d) The policy proposes candidates, measures those that the checker
admits, and keeps the fastest.}
\label{fig:arch}\label{fig:overview}
\end{figure*}
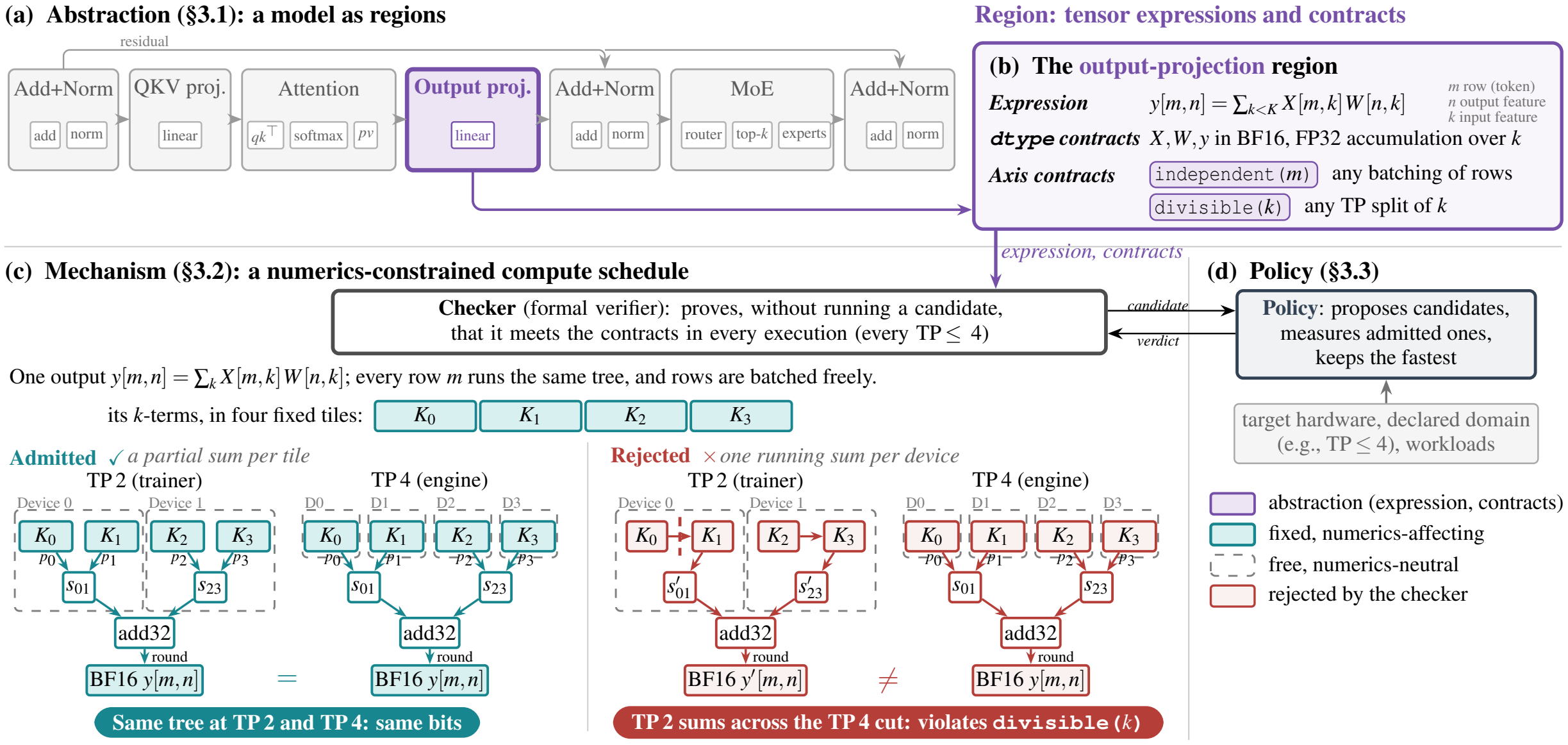

\def\ieOverviewPlaced{1}%

Reinforcement learning (RL) has become an important approach to improving
frontier large language models (LLMs). During RL post-training, an inference
engine generates responses to prompts (\emph{rollouts}), and a trainer
recomputes their token probabilities and updates the model weights. Current
open-source RL systems typically pair specialized inference engines for rollout
generation with training frameworks for policy
optimization~\cite{skyrl,hybridflow2024,slime}. With identical weights and
inputs, however, the trainer and the inference engine still compute different
token probabilities, a problem known as training-inference mismatch.

RL still works under this mismatch, but less effectively. It breaks
the on-policy assumption of policy gradients~\cite{yao2025rollout} and
can distort policy updates and destabilize training; recent studies isolate it
from stale weights and show that it alone alters RL
optimization~\cite{hu2026reinforcezero,zhong2026vexact}. Reports from
Thinking Machines Lab, DeepSeek, Z.ai, Moonshot AI, and Microsoft AI highlight
the importance of addressing training-inference
mismatch~\cite{he2025nondeterminism,deepseekv42026,glm52026,kimik32026,mai2026rlinfra},
with Thinking Machines Lab, DeepSeek, and Microsoft AI pursuing bitwise
alignment.

How a model is computed is decided by its \emph{compute
schedule}~\cite{tvm2018,triton2019,tilelang2025,tritondist2025,tirx2026,tilescale2026}:
which algorithm evaluates an operator, how the runtime batches and shards it,
and how a kernel splits and combines a reduction and where it rounds. Existing
systems make these choices for performance alone and
anew for each execution, from its shapes, batch, devices, and call boundaries
(\S\ref{sec:background}).

While effective for performance, this practice overlooks numerics. Because
floating-point arithmetic is non-associative and every result is rounded to its
dtype, some of these choices decide the output bits, so the bits follow the
execution. In RL post-training, the trainer and the inference engine evaluate
the same model on the same tokens, yet they often execute differently by
design: a
trainer evaluates whole sequences under heavy sharding,
whereas an inference engine favors lighter parallelism with continuous
batching and chunked prefill. Their schedules differ, and so do their bits.
These choices are also coupled: changing the tensor-parallel (TP) degree of a
row-parallel linear layer changes both how the reduction is
partitioned across devices and how each device's kernel splits its local
shard.

Existing work addresses pieces of this problem with case-specific rules, such
as batch-invariant kernels~\cite{he2025nondeterminism}, a fixed reduction tree
for tensor parallelism~\cite{zhang2026tbik}, or disabling split-KV in
attention~\cite{zhong2026vexact}. Most end-to-end deterministic RL systems
align the trainer and the inference engine by sharing the same physical
kernels across runtimes, often under matched or restricted parallelism
configurations~\cite{vllm2025bitwise,bai2026finishrl,hu2026reinforcezero,xin2026detent},
or by introducing workarounds such as replicating
weights~\cite{mai2026rlinfra}. In all of these, the choices are settled once
for all executions: the schedule is chosen for the bits and can no longer be
tuned for different workloads, runtimes, or hardware.

In this paper, we present \sys{}, a deterministic model execution system that
eliminates training-inference mismatch without limiting how the trainer and
the inference engine execute. \sys{} is built on three insights. First,
however an execution divides the work, it
divides the same logical computation, so what must stay invariant can be
declared once, at the model level. Second, only some of the choices are
\emph{numerics-affecting}; most of what makes runtimes and kernels fast is
\emph{numerics-neutral}: it changes where and when operations run, not which
operations produce an output. Third, invariance does not force a single
schedule: many schedules satisfy the same requirements yet perform differently
across hardware and workloads.

With these insights, \sys{} makes a model's numerical requirements
explicit and schedules computation under them (\S\ref{sec:design}). Its model
numerics abstraction partitions a model into \emph{regions} of tensor
expressions with \emph{contracts}
(Figure~\ref{fig:overview}a and~b): \texttt{dtype} contracts fix the
dtypes of a region's tensors and reductions, and three kinds of axis contracts
require every output to be computed by the same floating-point operations
whatever executes alongside it (\texttt{independent}), however many parallel
workers share a reduction (\texttt{divisible}), and however a sequence is
split across calls (\texttt{resumable}).

To satisfy the contracts in every execution, \sys{} schedules each region with
a \emph{numerics-constrained compute schedule}. It partitions the region
into hierarchical tiles (Figure~\ref{fig:levels}) and makes its numerics-affecting choices as functions of \emph{logical
coordinates}, never of a property of an execution. Any schedule that satisfies the contracts
yields the same bits in every execution, and a \emph{checker} admits a
schedule only if all its contracts hold (Figure~\ref{fig:overview}c).

Because the contracts specify invariance without hardcoding one conservative
rule, the schedule can again be chosen for speed: a hardware- and
workload-aware scheduling \emph{policy} selects an efficient one per region,
with the checker guaranteeing correctness without trusting the policy.
The numerics-neutral choices stay with each runtime, so the trainer and the
inference engine remain free to optimize for their own bottlenecks
(Figure~\ref{fig:overview}c).
Moreover, because a schedule fixes numerics rather than physical kernels,
different hardware can return the same bits wherever its instructions agree
on the operations of the schedule.

We implement \sys{} as a standalone, execution-invariant model library and
integrate it into the RL frameworks veRL, Slime, and SkyRL through their
runtimes vLLM, SGLang, and Megatron
(\S\ref{sec:impl}). On six RL workloads, the trainer reproduces the inference
engine's log-probability of every sampled token bit for bit while keeping
kernel performance competitive. Under identical framework versions and
configurations tuned for native performance, \sys{} reduces end-to-end time
per generated token by 4.1--21.5\% on five BF16 workloads with Qwen3.5,
Qwen3.8, and GLM-5.3-Flash and by 28.7\% on a mixed-precision
DeepSeek-V4.1-Flash with FP8 and FP4 weights. \sys{} also achieves zero
mismatch across GPU generations, such as NVIDIA Hopper and Blackwell GPUs in
BF16. To our knowledge, \sys{} is the first system to keep the trainer
and the inference engine bitwise identical across batch compositions, call
boundaries, dtypes, and all six parallelism dimensions.

\section{Background and Motivation}
\label{sec:background}
\label{sec:motivation}
\label{sec:req}

\subsection{Determinism Requirements in RL}
\label{sec:det}

In RL post-training, the inference engine
samples each token from the policy's next-token distribution to generate
rollout trajectories, while the trainer recomputes the sampled tokens'
log-probabilities and applies reward-based gradients for the policy update.
Even when the two evaluate the same model with identical weights, token
prefixes, and scoring settings, they can assign different log-probabilities to
the same token. This training-inference mismatch breaks the on-policy
assumption of policy gradient updates and degrades training
quality~\cite{yao2025rollout}.
Zhong et al.~\cite{zhong2026vexact} show that non-exact rollouts under
REINFORCE suffer reward degradation relative to a zero-mismatch reference.
For stability,
GLM-5~\cite{glm52026} uses a modified IcePop loss to suppress tokens whose training-inference probability
ratios deviate excessively. DeepSeek-V4~\cite{deepseekv42026} targets bitwise
alignment across pre-training, post-training, and inference with batch-invariant and deterministic kernels, for reproducibility and debuggability, and Microsoft AI~\cite{mai2026rlinfra}
reports improved RL evaluation scores with bitwise parity between the trainer
and the inference engine.

\subsection{Three Levels of Nondeterminism}
\label{sec:nondet}

Even with identical weights and inputs, choices made during execution can
alter a model's output bits. For example, because floating-point addition is
not associative, changing the order of a reduction can change its
result~\cite{he2025nondeterminism,zhang2026tbik}, and so can changing a
dtype or where a value is rounded. We group these sources of
nondeterminism by whether they arise in the algorithm, in the runtime, or in
kernels and communication. In our setting, both the trainer and the inference
engine disable capacity limits in mixture-of-experts (MoE)
routing~\cite{switchtransformer2022} and stochastic operations such as
dropout~\cite{pytorchdropout} and routing noise~\cite{shazeer2017moe}.

\subsubsection{Algorithm}
\label{sec:algo}

The trainer evaluates a whole sequence in one call, whereas the inference
engine computes the same tokens incrementally, in chunked prefill calls over
the prompt and decode calls that each add one token. For operators with
inter-token dependencies, these calls may use different algorithms that are mathematically equivalent but differ in the
grouping and order of their floating-point operations.

\paragraph{Self-attention.}
When computing the softmax denominator and weighted sum of values,
self-attention requires reductions along the key sequence
dimension~\cite{vaswani2017attention}. In a training or prefill call,
attention can process multiple queries simultaneously; during decode, the
inference engine may partition the keys and values along
the sequence dimension (split-KV), compute partial results separately, and then combine
them~\cite{dao2023flashdecoding}. This may change the reduction order, as
well as the execution order of rescaling operations in online
softmax~\cite{milakov2018online,flashattention}.

\paragraph{Linear attention.}
In Gated DeltaNet, a training or prefill call can expand the
recurrent state update formula through the chunkwise parallel
form to compute multiple tokens in parallel, whereas decode reads the
previously saved recurrent state
and updates it token by token~\cite{gdn2024,deltanetpar2024}, with a different
grouping and order of matrix multiplications and summations.

\subsubsection{Runtime}
\label{sec:runtime-exec}

The trainers (e.g., Megatron) and inference engines (e.g., vLLM, SGLang)
decide which input samples or requests form a batch and how they shard
workloads across devices.

\paragraph{Batching.}
Modern inference engines employ continuous batching~\cite{yu2022orca}, which
allows requests to enter and leave a batch dynamically. Kernels can follow
different reduction orders depending on the
batch size~\cite{he2025nondeterminism}. Even at a fixed batch size, changing batch
contents can affect an individual token's computation: in MoE models~\cite{gale2023megablocks}, they change the number of tokens
routed to each expert, leading to different shapes of its general matrix multiplication (GEMM) and thus different reduction orders~\cite{nvidia2026groupedgemm}.

\paragraph{Parallelism.}
\label{sec:parallelism-bg}
Runtimes shard computation across devices along six parallelism dimensions:
tensor (TP)~\cite{megatron2019}, context
(CP)~\cite{ringattention2023,deepspeedulysses2023,nvidiamegatroncp2026}, sequence
(SP)~\cite{korthikanti2022sp,nvidiamegatroncore2026}, expert
(EP)~\cite{shazeer2017moe,gshard2020,deepspeedmoe2022}, and data (DP) and pipeline
(PP)~\cite{narayanan2021megatron}. Their effect on an output depends on whether the sharded
axis is reduced. Consider a linear layer
$y[m,n]=\sum_k X[m,k]\,W[n,k]$. Sharding a reduced axis splits the
reduction across devices, whose partial results must be combined.
Row-parallel TP shards $k$, altering the reduction order both within and
across devices~\cite{zhang2026tbik}, and SP replaces the forward all-reduce
of such a layer with a reduce-scatter. TP also shards the vocabulary of the
final log-softmax. In self-attention, CP partitions keys and values along the
sequence axis, altering the reduction orders of the softmax denominator and
of the weighted sum of values. EP alters the order in which expert outputs
are combined for a token. Sharding an axis that is not reduced does not alter
a reduction order directly: each device computes its outputs independently,
but its local shape changes, and a kernel may then choose a different
reduction order~\cite{he2025nondeterminism}. Column-parallel TP shards $W$
along $n$, and TP shards attention heads in the same way. SP shards tokens for
operations without inter-token dependencies, such as LayerNorm, while CP shards
activations along the sequence axis. DP distributes samples across model replicas.
PP distributes layers across devices and passes activations between stages
without reducing across them.

\subsubsection{Kernel}
\label{sec:kernel}

Kernel and communication implementations directly determine how reductions
are split and combined, how values are represented and rounded, and how ties
are resolved in top-$k$ selections.

\paragraph{Reductions.}
Split-K kernels partition GEMM's reduction dimension across multiple thread
blocks, then combine their partial sums via reduction or atomic additions,
which do not fix an update order. Split-KV
kernels~\cite{flashattention} of the trainer and the inference engine may
partition the key sequence differently or combine partial results in
different orders. Across devices, collective implementations such as NVSwitch
offload through NVLink SHARP (NVLS~\cite{nvidia_nccl_nvls}) also determine how
partial results are combined.

\paragraph{Dtypes, quantization, and microscaling.}
Operand dtypes, accumulation dtypes, and the dtype conversion points decide how
intermediate values are represented and where they are rounded%
~\cite{nvidiacublas}. Weights, activations, and KV caches may also be
quantized~\cite{nvidiatefp8current,vllmfp8kvcache}; with delayed scaling, the scales
depend on statistics from earlier computations, so identical inputs alone do
not ensure bitwise agreement~\cite{nvidiatefp8delayed}.
Block-scaled (microscaling) formats such as MXFP8, MXFP4~\cite{ocpmx,mxformats2023}, and
NVFP4~\cite{nvfp42025} round each value relative to the other elements
sharing its scale%
~\cite{ocpmx,mxfp8recipes2025}, and their multiplication is
hardware-dependent: modern Tensor Cores fuse scaling and accumulation into one instruction%
~\cite{ptxisa,cutlassblackwell}, while other GPUs must
first dequantize weights to BF16~\cite{vllminkling2small}.

\paragraph{Discrete decisions.}
An MoE router scores the experts from each token's hidden state and
selects the top-\(k\)~\cite{deepseekv32024}; if experts tie at the cutoff, the
trainer and the inference engine may select different experts from identical
scores~\cite{pytorchtopk}.

\subsection{Observation and Insights}
\label{sec:insights}

The sources of mismatch in \S\ref{sec:nondet} are
choices of how the forward pass is computed: which algorithm evaluates an
operator, how the runtime batches and shards it, and how a kernel splits
and combines a reduction and where it rounds. Together, these choices
form a compute
schedule~\cite{tvm2018,triton2019,tilelang2025,tritondist2025,tirx2026,tilescale2026},
which existing
systems treat as a matter of performance alone: each level makes them anew
for each execution, with its shapes, batch, devices, and call boundaries,
so the output bits follow the execution. The levels are also coupled:
sharding changes the local shape of an operator, which changes how a
kernel splits its reductions. Fixing any single level in isolation
therefore cannot guarantee a bitwise match end to end, while constraining
execution across runtimes restricts parallelism and optimization choices
(\S\ref{sec:related}).

Three insights guide our design (\S\ref{sec:design}). First, however an
execution divides the work, into calls, across devices, or across the
compute units of a device, it divides the same logical computation. We
can therefore declare what must stay invariant at the model level, name
every piece by logical coordinates independently of the execution, and
govern all three levels with one hierarchical schedule. Second, only some
of the choices are numerics-affecting. Most of what makes runtimes and
kernels fast, such as device placement, output tiling, and pipelining,
changes where and when operations run, not which operations
produce an output, so fixing the numerics-affecting choices leaves these
numerics-neutral ones free. Third, invariance does not force a single
schedule: different ways of splitting and merging a reduction satisfy the
same requirements yet perform differently across hardware and workloads.
Separating verification from schedule selection allows a policy to pick
an efficient schedule rather than hardcoding case-specific rules.

\providecommand{\tp}[1]{TP~#1}
\ifdefined\ieOverviewPlaced\else\fi
\section{\sys{} Design}
\label{sec:design}

\sys{} separates what must stay invariant, how invariance is enforced,
and which schedule optimizes performance (Figure~\ref{fig:overview}).
The \textbf{abstraction} (\S\ref{sec:regions})
partitions a model into \emph{regions} of tensor expressions, each the
single declaration point for its \emph{contracts}
(Figure~\ref{fig:overview}a and~b).
The \textbf{mechanism} (\S\ref{sec:schedules}) is the
\emph{numerics-constrained compute schedule}, which makes its
numerics-affecting choices as functions of logical coordinates, never of
a property of an execution, and leaves its numerics-neutral choices to
each execution; a checker admits a schedule only if it satisfies the
contracts. The \textbf{policy} (\S\ref{sec:policy}) picks an admitted
schedule for performance, since the contracts leave the
numerics-affecting choices open.

In the example of Figure~\ref{fig:overview}b and~c, the output projection
of attention declares \texttt{divisible($k$)}, and for TP up to 4 its
schedule cuts the sum over $k$ into four tiles $K_0$ to $K_3$ and merges
their partial sums pairwise. The merge of $K_0$ and $K_1$ crosses two
devices at \tp{4} and happens inside one device at \tp{2}, so a device at
\tp{2} must cut its shard exactly where \tp{4} cuts across devices.
Inference at \tp{4} and training at \tp{2} thus run different placements
and round the identical FP32 root to the same BF16 bits; the checker
rejects a schedule that carries one running sum across that cut
(Figure~\ref{fig:overview}c).

\subsection{Regions and Contracts}
\label{sec:regions}
\label{sec:expression}
\label{sec:contracts}

\sys{} describes the forward pass of a model as \emph{regions}. A region
is an operator of the model, or a group of operators. It declares what
is computed: its tensors (inputs, outputs, and
explicit intermediates) and the tensor expressions that define each
output element over the full sequence. It also declares
\emph{contracts}, which state what must hold however it is computed:
\texttt{dtype} contracts fix the dtypes of tensors and reductions, and axis
contracts state which differences between executions must leave the
computation of every output element, and hence its bits, unchanged. An
\emph{execution} is one way of evaluating a region on
given inputs, with its own batching, device placement, and call
boundaries.

For example, the model block of Figure~\ref{fig:overview}a has seven
regions. The output projection is a single operator, whereas attention
groups two matrix products and a softmax. The output-projection
region (Figure~\ref{fig:overview}b) has tensors $X$, $W$, and $y$ and
the expression $y[m,n]=\sum_{k} X[m,k]\,W[n,k]$. Its \texttt{dtype} contracts
hold the tensors in BF16 and accumulate over $k$ in FP32, and its axis
contracts are \texttt{independent($m$)} and \texttt{divisible($k$)}.

\paragraph{Tensor expressions.}
Following standard index-based tensor
notation~\cite{tvm2018,ladder2024,roller2022}, an expression defines
each output element as a reduction of input terms over an ordered
reduction domain. The reduction may be a sum, a
softmax-weighted sum, a state recurrence, or a selection such as
top-$k$, and the domain a fixed axis, a causal prefix, or
a data-selected subset of coordinates (e.g., selected keys or experts).
An expression is purely mathematical: it specifies which terms
contribute to each output while leaving precision, algorithm choice, and
the order in which terms are combined unspecified.
A \emph{tile}~\cite{tirx2026,triton2019,tilelang2025,roller2022} is a
subdomain of an expression's index space identified
by \emph{absolute logical coordinates}.

\paragraph{\texttt{dtype} contracts.}
All precision decisions originate from the region; schedules make no
independent dtype choices.
First, \emph{tensor dtypes} bind every input, output, and explicit
intermediate of the region (a value that one equation of the expression
defines and another reads). Each tensor retains its declared dtype
whether it stays inside a fused computation, crosses devices, or
persists across calls.

Second, \emph{reduction dtypes} specify the accumulator dtype and the
dtype of each \emph{operand}, a factor of a term that is computed and
not read from a tensor. A reduction may also declare dtypes for
partial results exchanged across tiles and for combining them
(\S\ref{sec:schedules}), allowing a projection to emit BF16 partials or
log-softmax to merge normalizers in FP64.

For example, the queries, keys, values, and outputs of an attention
region (Figure~\ref{fig:overview}a) are usually BF16 tensors; the
indexer of DeepSeek Sparse
Attention~\cite{deepseekv32,glm52026} reads FP8 vectors, and
DeepSeek-V4.1-Flash~\cite{deepseekv41flash} keeps keys and values in
FP4. The exponentiated scores are summed unrounded for the softmax
normalizer, but each is a BF16 operand where it multiplies its value.
A block-scaled format such as MXFP8~\cite{mxformats2023} requires no
special construct: each block is a tile carrying a
\texttt{(codes, scale)} \texttt{dtype} contract.

\begin{table}[t]
\centering\footnotesize
\setlength{\tabcolsep}{2pt}
\begin{tabularx}{\linewidth}{@{}>{\raggedright\arraybackslash}Xll@{}}
\toprule
Execution difference & Applies to & Handled by\\
\midrule
Batching & batch & \texttt{independent}\\
TP, column-parallel linear & output feature & \texttt{independent}\\
TP, attention & head & \texttt{independent}\\
SP or CP, token-wise ops & position & \texttt{independent}\\
\midrule
TP or SP, row-parallel linear & input feature & \texttt{divisible}\\
TP, log-softmax & vocabulary & \texttt{divisible}\\
EP, mixture of experts & expert & \texttt{divisible}\\
CP, attention & key position & \texttt{divisible}\\
\midrule
Prefill and decode, attention & query position & \texttt{resumable}\\
Prefill and decode, linear attn. & sequence position & \texttt{resumable}\\
\midrule
DP & input assignment & no additional contract\\
PP & stage interface & region boundary\\
Precision and quantization & tensor, reduction & \texttt{dtype} contract\\
Selection ties & candidate & axis contract\\
\bottomrule
\end{tabularx}
\caption{Contracts for the execution differences in \S\ref{sec:req}.
DP assigns inputs to replicas and introduces no additional
reduction-order constraints in the forward pass.}
\label{tab:axes}\label{tab:contracts}
\end{table}

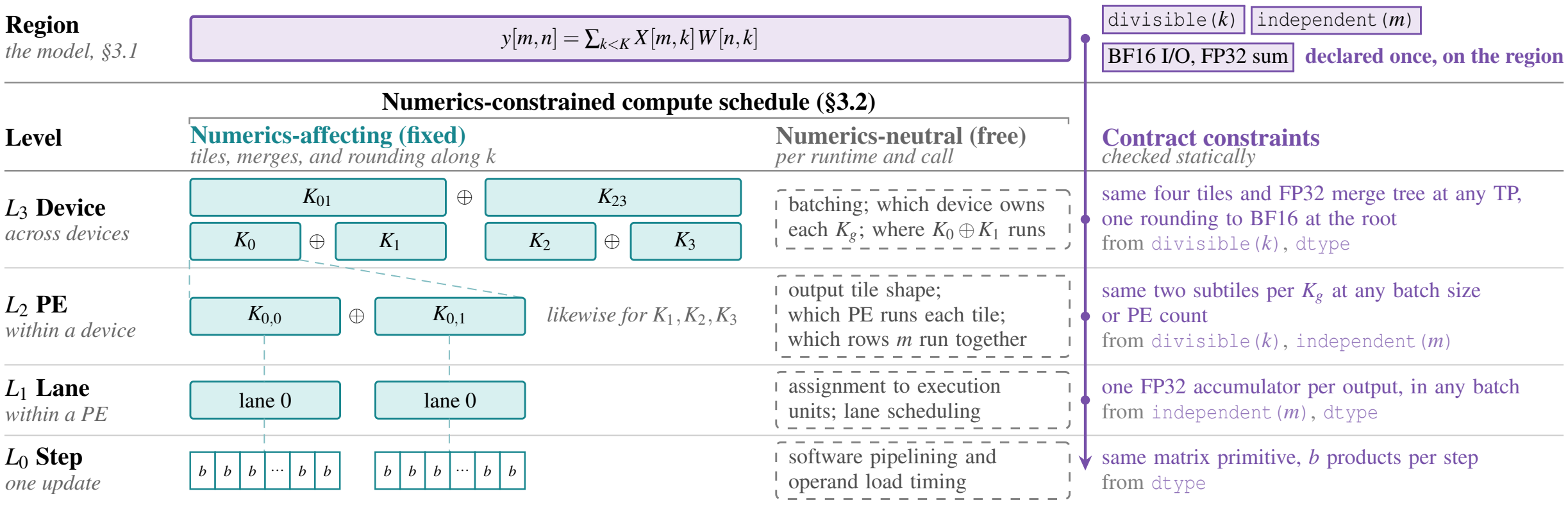
\begin{figure*}[t]
\centering
\resizebox{\linewidth}{!}{%
\begin{tikzpicture}[ie,
  lv tile/.style={draw=ieFixD,fill=ieFixF,rounded corners=1pt,line width=.6pt,
    inner sep=0pt,font=\scriptsize,minimum height=4.2mm},
  lv step/.style={draw=ieFixD,fill=white,line width=.5pt,inner sep=0pt,
    font=\tiny,minimum height=4.2mm,minimum width=2.9mm},
  lv zoom/.style={draw=ieFixD!55,line width=.4pt,densely dashed},
  lv lev/.style={anchor=west,inner sep=0pt,align=left,font=\footnotesize},
  lv txt/.style={anchor=west,inner sep=0pt,align=left,font=\scriptsize},
  lv hd/.style={anchor=west,inner sep=0pt,font=\footnotesize\bfseries},
  lv sub/.style={anchor=west,inner sep=0pt,
    font=\scriptsize\itshape\mdseries,text=black!55},
  lv op/.style={font=\scriptsize,inner sep=0pt},
  lv free/.style={lv txt,ie free,text width=3.05cm,inner xsep=4pt,
    inner ysep=2pt,text=black!70}]
 \def\lvC#1{{\setlength{\fboxsep}{1.3pt}\setlength{\fboxrule}{.6pt}%
   \fcolorbox{ieSpecD}{ieSpecF}{\texttt{#1}}}}
 \def\lvD#1{{\setlength{\fboxsep}{1.3pt}\setlength{\fboxrule}{.6pt}%
   \fcolorbox{ieSpecD}{ieSpecF}{\vphantom{\texttt{(}}#1}}}
 \def\lvW#1{{\scriptsize\itshape\color{black!60}#1}}
 \def\lvS#1{{\color{black!50}from #1}}
 \def\lvK#1{{\color{ieSpecD!80}\texttt{#1}}}
 \def\lvya{0}
 \def\lvyb{-1.8}\def\lvyc{-2.3}\def\lvym{-2.05}
 \def\lvyd{-3.15}\def\lvyl{-4.1}\def\lvye{-4.9}
 \def\lvT#1#2#3#4{\node[lv tile,anchor=west,minimum width={(#3-#2)*1cm}]
   at (#2,#1) {#4};}

 \node[lv lev] at (0,\lvya) {\textbf{Region}\\[-1.5pt]\lvW{the model,
   \S\ref*{sec:regions}}};
 \node[draw=ieSpecD,fill=ieSpecF,rounded corners=1pt,line width=.9pt,
   inner sep=0pt,minimum height=5mm,minimum width=9.98cm,anchor=west,
   font=\scriptsize] at (2.1,\lvya)
   {$y[m,n]=\sum_{k<K}X[m,k]\,W[n,k]$};
 \node[lv txt] at (12.45,\lvya)
   {\lvC{divisible($k$)}\ \lvC{independent($m$)}\\[1.5pt]
    \lvD{BF16 I/O, FP32 sum}\ \ {\bfseries\color{ieSpecD}declared once, on
    the region}};
 \draw[draw=black!45,line width=.5pt] (0,-.5) -- (17.7,-.5);

 \node[lv hd,anchor=center] at (7.09,-.74) {Numerics-constrained compute
   schedule (\S\ref*{sec:schedules})};
 \draw[draw=black!45,line width=.5pt] (2.1,-.97) -- (2.1,-.9) --
   (12.08,-.9) -- (12.08,-.97);
 \node[lv hd] at (0,-1.12) {Level};
 \node[lv hd,text=ieFixD] at (2.1,-1.12) {Numerics-affecting (fixed)};
 \node[lv sub] at (2.1,-1.35) {tiles, merges, and rounding along $k$};
 \node[lv hd,text=black!60] at (8.75,-1.12) {Numerics-neutral (free)};
 \node[lv sub] at (8.75,-1.35) {per runtime and call};
 \node[lv hd,text=ieSpecD] at (12.45,-1.12) {Contract constraints};
 \node[lv sub] at (12.45,-1.35) {checked statically};
 \draw[draw=black!45,line width=.5pt] (0,-1.5) -- (17.7,-1.5);
 \foreach \y in {-2.6,-3.7,-4.5}
   \draw[draw=black!20,line width=.4pt] (0,\y) -- (17.7,\y);

 \node[lv lev] at (0,\lvym) {$L_3$ \textbf{Device}\\[-1.5pt]\lvW{across
   devices}};
 \node[lv lev] at (0,\lvyd) {$L_2$ \textbf{PE}\\[-1.5pt]\lvW{within a
   device}};
 \node[lv lev] at (0,\lvyl) {$L_1$ \textbf{Lane}\\[-1.5pt]\lvW{within a PE}};
 \node[lv lev] at (0,\lvye) {$L_0$ \textbf{Step}\\[-1.5pt]\lvW{one update}};

 \lvT{\lvyb}{2.1}{5}{$K_{01}$}
 \lvT{\lvyb}{5.45}{8.35}{$K_{23}$}
 \lvT{\lvyc}{2.1}{3.35}{$K_0$}
 \lvT{\lvyc}{3.75}{5}{$K_1$}
 \lvT{\lvyc}{5.45}{6.7}{$K_2$}
 \lvT{\lvyc}{7.1}{8.35}{$K_3$}
 \node[lv op] at (5.225,\lvyb) {$\oplus$};
 \foreach \x in {3.55,6.9} \node[lv op] at (\x,\lvyc) {$\oplus$};
 \draw[lv zoom] (2.1,\lvyc-.21) -- (2.1,\lvyd+.21);
 \draw[lv zoom] (3.35,\lvyc-.21) -- (5.9,\lvyd+.21);
 \lvT{\lvyd}{2.1}{3.8}{$K_{0,0}$}
 \lvT{\lvyd}{4.2}{5.9}{$K_{0,1}$}
 \node[lv op] at (4,\lvyd) {$\oplus$};
 \foreach \x in {2.1,4.2}{
   \lvT{\lvyl}{\x}{\x+1.7}{lane 0}
   \draw[lv zoom] (\x+.85,\lvyd-.21) -- (\x+.85,\lvyl+.21);
   \draw[lv zoom] (\x+.85,\lvyl-.21) -- (\x+.85,\lvye+.21);}
 \foreach \x in {2.1,4.2}{
  \foreach \i/\t in {0/$b$,1/$b$,2/$b$,3/$\cdot\!\cdot\!\cdot$,4/$b$,5/$b$}
   \node[lv step,anchor=west,minimum width=2.83mm] at (\x+.2833*\i,\lvye)
     {\t};}
 \node[font=\scriptsize\itshape,text=black!60,inner sep=0pt,anchor=west]
   at (6.15,\lvyd) {likewise for $K_1,K_2,K_3$};

 \node[lv free] at (8.75,\lvym) {batching; which device owns\\ each
   $K_g$; where $K_0\oplus K_1$ runs};
 \node[lv free] at (8.75,\lvyd) {output tile shape;\\ which PE runs each
   tile;\\ which rows $m$ run together};
 \node[lv free] at (8.75,\lvyl) {assignment to execution\\ units; lane
   scheduling};
 \node[lv free] at (8.75,\lvye) {software pipelining and\\ operand load
   timing};

 \draw[ie clamp,draw=ieSpecD,-{Stealth[length=1.7mm,width=1.5mm]}]
   (12.27,\lvya) -- (12.27,\lvye);
 \foreach \y in {\lvya,\lvym,\lvyd,\lvyl}
   \fill[ieSpecD] (12.27,\y) circle (1.5pt);
 \node[lv txt,text width=5.25cm,text=ieSpecD] at (12.45,\lvym)
   {same four tiles and FP32 merge tree at any TP,\\
    one rounding to BF16 at the root\\
    \lvS{\lvK{divisible($k$)}, \lvK{dtype}}};
 \node[lv txt,text width=5.25cm,text=ieSpecD] at (12.45,\lvyd)
   {same two subtiles per $K_g$ at any batch size\\ or PE count\\
    \lvS{\lvK{divisible($k$)}, \lvK{independent($m$)}}};
 \node[lv txt,text width=5.25cm,text=ieSpecD] at (12.45,\lvyl)
   {one FP32 accumulator per output, in any batch\\
    \lvS{\lvK{independent($m$)}, \lvK{dtype}}};
 \node[lv txt,text width=5.25cm,text=ieSpecD] at (12.45,\lvye)
   {same matrix primitive, $b$ products per step\\
    \lvS{\lvK{dtype}}};
\end{tikzpicture}}
\caption{Tiles of the output projection in Figure~\ref{fig:arch}c at
every level. The top row is the region, whose expression and contracts are
declared once. Below it, the numerics-constrained compute schedule fixes
the tiles of the sum over $k$, their merges, and the one rounding, and
leaves the numerics-neutral choices to each runtime and call. Along $k$,
each worker is assigned whole tiles, and the rows along $m$ may be grouped
freely at every level. Each device tile has two processing element (PE)
tiles with one lane each, and the matrix primitive of $L_0$ takes $b$
products per step. The purple column shows what the contracts require at
each level. $\oplus$ denotes an FP32 merge.}
\label{fig:levels}
\end{figure*}

\paragraph{Axis contracts.}
By the \emph{numerics} of an output element we mean the floating-point
computation that produces it in an execution: which operations it
applies, to which input elements and earlier results, in which order,
and to which dtype it rounds each result. Given the inputs, the numerics
decide the element's bits. An
axis contract names an axis along which executions may divide the region,
and requires every output element's numerics to be the same however the
axis is divided. It does not say what the numerics are; apart from the
declared dtypes, that is the schedule's choice (\S\ref{sec:schedules}).
The three kinds decompose the execution
differences in \S\ref{sec:nondet} along three orthogonal dimensions
(Table~\ref{tab:contracts}):

\begin{itemize}[leftmargin=*,nosep]
  \item \textbf{\texttt{independent(a)} (horizontal isolation).}
  Applies to non-reduction axes. Coordinates along $a$ may be arbitrarily
  grouped or sliced, but every output's numerics must be invariant to
  co-scheduled coordinates and execution tile extent. For instance, a
  request's reduction cannot change its split with batch size.

  \item \textbf{\texttt{divisible(a)} (spatial parallel reduction).}
  Applies to reduction axes. Regardless of how terms along $a$ are sharded across
  devices or subdivided across parallel compute units within a device,
  every supported assignment must cover the reduction domain
  exactly once and reconstruct the same logical partials and merge order.

  \item \textbf{\texttt{resumable(a)} (temporal incremental execution).}
  Applies to causal sequence axes (distinct from
  \texttt{independent(position)}, which holds only without inter-token
  dependence). Whether a prefix runs in one full-sequence call
  or across multiple incremental calls,
  each position's numerics depend solely on its absolute
  prefix, and every cross-call dependency must reside explicitly in
  preserved state (e.g., cached keys and values for attention, or
  recurrent state for linear attention) whose bits match the single-call
  execution.
\end{itemize}

Finally, for a selection (e.g., the Top-$k$ over experts in
Figure~\ref{fig:overview}a), ties at the cutoff are governed by
the corresponding axis contract, so all executions agree on both the
selected indices and their order.
The contracts of a region hold over a declared \emph{domain}: the
admitted inputs and executions (e.g., no NaN values, TP up to 4).

\paragraph{Regions of a model.}
A model is partitioned into regions along three boundaries: (1) explicit
materialization points shared across consumers (e.g., the residual
stream in Figure~\ref{fig:overview}a), (2) transitions where an axis
changes its parallelism or invariance role (e.g., QKV projection,
attention, and output projection), and (3) boundaries of algorithmic
fusion where intermediate values need not be materialized (e.g.,
attention scores or MoE expert sums). Regions form a directed acyclic
graph with matching tensor shapes and dtypes on every edge; implicit
casts at region boundaries are disallowed.

\subsection[Numerics-Constrained Compute Schedules and Verification]{Numerics-Constrained Compute\\Schedules and Verification}
\label{sec:schedules}
\label{sec:tiles}
\label{sec:check}
\label{sec:acceptance}

A region states what is computed and what must hold. How it is computed,
in every execution of its declared domain, is its \emph{compute
schedule}. The hardware that computes it forms a
hierarchy: a cluster has devices, a device has parallel processing
elements (PEs), and a PE interleaves several lanes of work. A schedule in
\sys{} covers the whole hierarchy at once: it recursively subdivides a
region, outputs and reductions alike, into \emph{hierarchical tiles}
that follow its levels (Figure~\ref{fig:levels}), from the device level
down to individual \emph{steps}, and every sub-tile retains its absolute
logical coordinates. A step is a tile of the lowest level: a single
update, whose operations and internal rounding the schedule fixes as a
unit.

\paragraph{Numerics-affecting choices.}
The contracts of a region constrain the numerics of each output element
and
leave everything else to the execution. They thereby divide the choices
that a schedule makes at each level into two kinds. A choice is
\emph{numerics-affecting} if it decides part of an output element's
numerics (\S\ref{sec:contracts}). The \texttt{dtype} contracts fix
the dtypes of tensors, accumulators, and operands; the schedule chooses
the rest: which algorithm evaluates an expression
(e.g., a token-by-token or a chunkwise recurrence), which operations a
step applies, how a reduction is cut into partial results at each level
and in which order they merge (pairwise as a tree or one after another as
a chain), and which state passes along a recurrence or between calls. The
axis contracts require each of these choices to come out the same
however executions divide the declared axes, so the trainer and the
inference engine must agree on them.

\paragraph{Numerics-neutral choices.}
A choice is \emph{numerics-neutral} if it decides no part of any output
element's numerics, only how an execution carries the numerics out. Such
choices include how the outputs along an \texttt{independent} axis are
grouped into tiles, which device or PE computes a tile, how loads are
pipelined, and how communication overlaps computation. The contracts
leave them to the execution: they may follow its batch
size, and can differ between the trainer and the inference engine, and
from one call to the next.

Tiling can be of either kind (\S\ref{sec:regions}): a cut that splits a
reduction into partial results is numerics-affecting, since it decides
part of the order in which its terms are combined, whereas a cut between
outputs is numerics-neutral, since it only groups them.
Figure~\ref{fig:levels} shows both kinds for the output projection.

\paragraph{Numerics-constrained compute schedules.}
A \emph{numerics-constrained compute schedule} is a compute schedule
that \emph{satisfies} the contracts of its region: every output element
is computed in the declared dtypes and, for each input, has the same
numerics in every execution of the declared domain
(\S\ref{sec:contracts}). Its numerics-affecting choices are therefore
functions of logical coordinates, never of a property of an execution
such as its batch size, its number of devices, or where a call begins.
For example, a
cut that splits a reduction into partial results lies at a fixed offset
from the origin of its axis or of the enclosing tile. A variable-length
axis is cut into tiles of a fixed size from its first term, so that no
cut moves as the axis grows, and a data-selected domain is sorted by
tensor coordinate and cut by offset in the sorted list.

Any such schedule makes the trainer and the inference engine match bit
for bit: on the same inputs, an output element has the same bits in
every execution, provided all devices return the same bits for each
operation of the schedule. Each region thus
supplies its consumers with the same input bits in every execution, and
the match extends along the graph of regions (\S\ref{sec:regions}) to
the whole model.

\paragraph{Satisfying the contracts.}
Contracts are declared once, on the region, yet they bind every level of
the hierarchy (Figure~\ref{fig:levels}), because the cuts, merges, and
steps of all levels together make up an output element's numerics. The
\texttt{dtype} contracts bind every tile alike: a partial result is rounded to
its declared dtype before its merge, even when the merge is local to one
device. The three kinds of axis contract
differ in where an execution's division along the axis may fall
relative to the tiles: between outputs along an \texttt{independent}
axis, on tile boundaries along a \texttt{divisible} axis
(Figure~\ref{fig:overview}c), and anywhere, even inside a tile, along a
\texttt{resumable} axis (Figure~\ref{fig:ir}).

\begin{figure}[tb]
\centering
\resizebox{\linewidth}{!}{%
\begin{tikzpicture}[ie,
  call/.style={draw=ieGpuD,fill=ieGpuF,rounded corners=1pt},
  path name/.style={anchor=east,inner sep=0pt,font=\footnotesize},
  interval/.style={align=center,inner sep=0pt,font=\footnotesize}]
  \node[path name] at (1.25,.85) {One call};
  \path[call] (1.4,.53) rectangle (8,1.17);
  \node[interval] at (4.7,.85)
    {$[0,T)$\\[-1pt]\scriptsize 1 row per block};

  \node[path name] at (1.25,0) {Two calls};
  \path[call] (1.4,-.32) rectangle (3.53,.32);
  \node[interval] at (2.465,0)
    {$[0,c)$\\[-1pt]\scriptsize 1 row per block};
  \path[call] (5.45,-.32) rectangle (8,.32);
  \node[interval] at (6.725,0)
    {$[c,T)$\\[-1pt]\scriptsize up to 32 rows per block};
  \draw[ie arr] (3.53,0) -- (5.45,0);
  \node[above,inner sep=1.5pt,font=\scriptsize] at (4.49,0)
    {FP32 $S_c[r]$};
\end{tikzpicture}}

\smallskip
{\small
$\begin{aligned}
 S_{t+1}[r] &= \operatorname{add}_{32}
    \bigl(S_t[r],\mathrm{FP32}(X[r,t])\bigr),\\
 Y[r,t] &= \mathrm{BF16}\bigl(S_{t+1}[r]\bigr).
\end{aligned}$\par}
\caption{A row-wise prefix sum with BF16 inputs and outputs. At a cut
$0<c<T$, the continuation may assign row $r$ to a different lane.
Its first addition must consume the FP32 state the full call carries
across $c$.}
\label{fig:ir}
\end{figure}

\paragraph{Checking.}
A checker, a formal verifier, decides whether a schedule that the policy proposes
(\S\ref{sec:policy}) satisfies its contracts. The contracts speak of
every execution of the declared domain, so the checker does not run the
schedule. From the schedule it derives the numerics of each output
element, with shapes, logical coordinates, and call boundaries as
symbols, and then covers the executions contract by contract. For a
\texttt{dtype} contract, it follows each declared value from where it is
computed to where it is used, and looks for a rounding that is missing
or comes too late. For \texttt{independent($a$)}, it fixes one output
and looks for any dependence of its numerics on the other coordinates
along $a$ or on their number. For \texttt{divisible($a$)}, it goes
through the supported degrees of sharding along $a$: at each, it checks
that the tiles of the workers are disjoint and cover the reduction, and
compares their merged partial results with the unsharded computation.
For \texttt{resumable($a$)}, it takes a cut at an arbitrary position
$c$, even inside a tile, compares the next update from the saved state
with the same update of the uninterrupted schedule
(Figure~\ref{fig:ir}), and applies this position by position, which
covers any partition into calls. The checker admits a schedule
only when every contract passes.

\subsection{Scheduling Policy}
\label{sec:policy}

\begin{algorithm}[t]
\caption{Example propose-and-verify policy.}
\label{alg:policy}
\KwIn{region $R$, hardware $H$, workloads $W$}
\KwOut{numerics-constrained schedule for $R$}
$s \leftarrow \textsc{Initial}(R, H, W)$\;
$\mathit{best} \leftarrow \bot$\;
\While{$s \neq \bot$}{
  \If(\tcp*[f]{contracts of $R$}){$\textsc{Verify}(s, R)$}{
    $t \leftarrow \textsc{Measure}(s, H, W)$\;
    \lIf{$\mathit{best} = \bot$ \textbf{or} $t < t_{\mathit{best}}$}{$\mathit{best} \leftarrow s$}
  }
  $s \leftarrow \textsc{Propose}(R, s)$\;
}
\Return{$\mathit{best}$}
\end{algorithm}

The contracts leave open how the numerics-affecting choices are made.
For example, a projection may cut its sum into four tiles or into eight;
the two schedules may round differently, and both satisfy its contracts.
Which admitted schedule a region uses is a question of performance: the
trainer and the inference engine run different workloads, and a schedule
that suits one can cost the other. We give one policy as an example, a
\emph{propose-and-verify} loop (Algorithm~\ref{alg:policy}). It
verifies each candidate against the contracts with the checker, measures
a verified one on the workloads with the numerics-neutral choices tuned
for each execution, and proposes the next candidate, which differs in
its numerics-affecting choices, from the outcome of the check and of the
measurement.

\textsc{Propose} is replaceable, and it is where existing work fits.
Auto-schedulers and tile-based
compilers~\cite{tvm2018,ansor2020,rammer2020,roller2022,welder2023,ladder2024}
and their distributed
extensions~\cite{tritondist2025,tilescale2026} already optimize the
choices of a compute schedule for performance and can propose
candidates, and so can agent-based
optimizers~\cite{avo2026,cake2026,tilefoundry2026}; a schedule that
earlier work fixes by hand, such as a bitwise-reproducible
GEMM~\cite{he2025nondeterminism,taming2026,zhang2026tbik}, is a candidate as
well. Whatever proposes a candidate, only a verified one is used, so the
guarantee requires no trust in the policy. This policy is not the focus
of this paper; as \S\ref{sec:eval} shows, it already performs comparably
to the native implementations, and we expect more advanced policies to
explore the space further.

\section{Implementation}
\label{sec:impl}

\sys{} is a standalone, execution-invariant model library that directly
realizes the contracts and schedules in \S\ref{sec:design}. Offline, \sys{}
selects a numerics-constrained schedule for each region and checks compiled
kernels against it (\S\ref{sec:checking-kernels}, \S\ref{sec:kernels}); online,
thin adapters host a single model definition inside each runtime
(\S\ref{sec:runtime}). \sys{} targets NVIDIA Hopper and Blackwell GPUs,
supports DeepSeek-V4.1-Flash, GLM-5.3-Flash, and the Qwen3.5 architecture
(dense and MoE, shared by Qwen3.6 and Qwen3.8), and integrates with vLLM,
SGLang, and Megatron, enabling SkyRL, veRL, and Slime through their entry
points. It consists of about 105K lines of Python and 70K lines of CUDA/C++,
excluding tests and vendored kernels.

\subsection{Two-Stage Realization and Verification}
\label{sec:checking-kernels}

\paragraph{Stage 1: Schedule selection.}
We implement an agent-based instance of the propose-and-verify policy
(Algorithm~\ref{alg:policy}): given a region with its contracts, the target
hardware, and the workloads, a coding agent proposes candidate schedules,
the checker verifies each against the contracts (\S\ref{sec:check}), and
the fastest verified candidate is selected. The selected schedules are
exported as a single
versioned module that both the trainer and the inference engine load. The
agent chooses each region's algorithm and its cuts and merge order at every
level; in the selected schedules, a reduction is split into a power-of-two number of equal segments, selected
once for the target hardware and workloads, and merged as an adjacent tree
within and then across devices; a recurrence advances its state once per
fixed-size chunk (\S\ref{sec:cpr}).

\paragraph{Stage 2: Kernel lowering and PTX checking.}
Given an admitted schedule, each region is implemented as custom kernels and
checked at the binary level by a \emph{PTX checker}, which confirms that the compiled
PTX matches the schedule. For a given shape and launch plan (the grid, the
split of the reduction, and where partial results merge), it interprets the
PTX with concrete addresses and symbolic floating-point inputs, tracks the
happens-before order established by barriers, and compares every output or
state word's expression against the schedule's; an unmodeled instruction or
data race leaves the kernel unverified. For example, on B200, all
95,296 BF16 output expressions of our GEMM matched the schedule's, over 33
shapes under the default launch plan and 11 further launch plans.
In grouped-query attention, the check exposed a mask mismatch where a positive
scale rounding to FP32 zero causes the kernel to return NaNs while the schedule
yields a finite value. Thus, a schedule is used only after the checker
admits it.

\subsection{Schedule-Conforming Kernels}
\label{sec:kernels}
\label{sec:patterns}
\label{sec:performance}

\paragraph{Compute kernels.}
With reduction cuts fixed by the schedule, kernels stay fast through three
common strategies. First, they extract parallelism from \texttt{independent}
axes through numerics-neutral choices (output tile shapes, warp
specialization, and pipeline depth per call), splitting a reduction only at schedule segment boundaries when
outputs are few (as in decode). Second, CTAs computing partial results write to
separate buffer entries and merge them in tree order, avoiding floating-point
atomics. Third, elementwise operators, norms, and rotary embeddings fuse into
neighboring prologues or epilogues while preserving every rounding declared by
the \texttt{dtype} contracts. With these strategies, our kernels perform comparably to
the native kernels in rollout decode; because the agent-based policy selects
schedules for a decode batch, several prefill kernels remain slower than
native (\S\ref{sec:kernel-perf}).

\paragraph{Model-specific operators.}
Top-$k$ expert selection breaks ties by expert index. For mixed-precision DeepSeek-V4.1-Flash, dense projections run MXFP8 (E4M3 weights and activations
with UE8M0 scales per 32 channels), routed experts run FP8$\times$FP4, the
indexer uses FP8, and the compressed KV cache stores NVFP4 records; quantization
happens in fixed blocks of 32 (16 for NVFP4) elements as declared by the
regions' \texttt{dtype} contracts, and the trainer runs the same kernels in
forward while maintaining BF16 master weights with straight-through updates.

\paragraph{Chunked linear attention.}
\label{sec:cpr}
Gated DeltaNet is usually computed chunkwise in training and prefill and
token by token in decode (\S\ref{sec:algo}), which round differently. \sys{}
computes it chunkwise everywhere, with fixed-size chunks from position~0: the
state advances once per chunk, and a token's output depends on the state at
the start of its chunk and the earlier tokens of the chunk. Training,
prefill, and context parallelism compute a chunk in parallel; decode computes
the same rows one token at a time from the stored rows of the open chunk, with
the same operations for every token. This tradeoff
increases memory usage: besides the state, the engine stores per-token rows
(keys, values, and intermediates such as the deltas) for one chunk per
request. In practice, it can be resolved with hierarchical cache offloading.

\paragraph{Communication.}
\label{sec:comm}
\label{sec:communication}
\sys{} uses collectives only for data movement and runs every combine in its
own kernels, in the schedule's tree order. Partial results travel in the
dtype the schedule declares for them, such as FP32, which can double the
traffic of a BF16 all-reduce; \sys{} reduces this cost by overlapping
communication with computation.

\paragraph{Compiler settings.}
Because \texttt{nvcc} can implicitly contract FMAs, flush subnormals, or
approximate division and square root, \sys{} builds its forward kernels so
that the compiler makes none of these changes, and writes each operation
whose rounding a schedule fixes, fused multiply-adds included, as explicit
PTX (e.g., \texttt{fma.rn}, \texttt{cvt.rn.bf16}). A build digest over flags,
headers, and sources guarantees that, on one GPU generation, the trainer and
the inference engine load the same binary; across generations, they load
different kernels that follow the same schedule, as described next.

\paragraph{Cross-hardware kernels.}
\label{sec:hetero}
Across GPU generations, the trainer and the inference engine run different
kernels that agree on the computation schedule, and return the same bits
wherever the instructions agree on the schedule's primitive operations
(\S\ref{sec:schedules}). Hopper and Blackwell agree in BF16:
\texttt{wgmma} and \texttt{tcgen05.mma} accumulate
identically~\cite{mmasim2025}, as our measurements confirm, and every MUFU
instruction agrees on all $2^{32}$ inputs. For GEMM, attention, and Gated DeltaNet, we write one kernel
per generation, differing only in numerics-neutral choices such as output
tiles, warp roles, and pipeline depth. This enables bit-exact H100 vLLM
rollouts and B200 Megatron scoring (\S\ref{sec:hetero-e2e}).

\subsection{Standalone Model Library and Runtime Integration}
\label{sec:runtime}

\paragraph{Unified model and thin adapters.}
A model is written once in PyTorch with \sys{} operators and captured into an
FX graph, which \sys{} partitions into pipeline stages, shards across devices, and
assigns experts according to each runtime's parallelism configuration. Thin
adapters host the local model using native extension points (a worker plugin in
vLLM and an entry class in SGLang) and bind operators to schedule-conforming
kernels and collectives, leaving scheduling, memory management, and weight
synchronization to the runtime.

\paragraph{State specification and serving features.}
Rather than managing cross-call state itself, each stateful operator declares
what its \texttt{resumable} axis preserves via a \texttt{StateSpec} (shape,
dtype, TP sharding, per-token or per-request granularity, and retention).
Adapters map these declarations onto the inference engine's state manager: paged KV
caches for attention, the latent pool for MLA, and per-request hybrid slots for
Gated DeltaNet's FP32 recurrent and convolution states and the rows of its
open chunk (\S\ref{sec:cpr}). The inference engine allocates,
evicts, and swaps entries while \sys{} kernels compute their contents. This
keeps the inference engine's serving features: \emph{chunked prefill} and \emph{prefix
caching} follow directly from the \texttt{resumable} contract
(Figure~\ref{fig:ir}, with Gated DeltaNet saving state at block boundaries),
and \emph{CUDA graphs} remain exact across padded batches because padding lies
on an \texttt{independent} axis, variable-length reductions cut by declared
maximum length rather than actual length, kernel and collective selection runs
eagerly before capture, and weight updates and sleep/wake preserve buffer
addresses.

\paragraph{Megatron integration.}
The trainer adapter wraps each pipeline stage as a native Megatron module,
keeping Megatron's pipeline schedule, sequence parallelism, distributed
optimizer, and checkpointing unchanged while pinning configuration fields that
affect numerics. For packed training sequences, \sys{} resets positions and
restarts sequence-axis reductions at each sequence boundary to match the inference
engine's offsets. Bitwise agreement with the inference engine requires only
the forward kernels to match, since the engine runs no backward pass; all
forward kernels are our own. A backward kernel only needs to be deterministic
from run to run, or copies of a replicated weight would diverge, so we vendor
existing backward kernels that use no floating-point atomics.

\section{Evaluation}
\label{sec:eval}
We evaluate \sys{}'s bitwise consistency and system efficiency across four
aspects:
(1)~\textit{Framework-agnostic end-to-end RL (\S\ref{sec:e2e}).}
Across six RL workloads in three RL frameworks, \sys{} achieves zero
training-inference mismatch while reducing end-to-end time per generated token
by 4.1--28.7\%. We further analyze the performance gains in trainer scoring and
actor updates, as well as the overhead in generation.
(2)~\textit{Kernel performance (\S\ref{sec:kernel-perf}).}
At RL shapes on B200, \sys{} kernels run at 0.77--1.61$\times$ the speed of
the kernels vLLM calls in rollout decode and 0.19--1.88$\times$ in prefill and
trainer forward (Figure~\ref{fig:kernel-speedup}). On H100, they run at
0.77--1.51$\times$ in rollout decode and 0.56--4.62$\times$ in prefill and
trainer forward.
(3)~\textit{Parallelism sweep (\S\ref{sec:para-sweep}).}
On both Hopper and Blackwell GPUs, \sys{} achieves bitwise-identical
full-vocabulary log-probabilities across 23 parallelism configurations of
trainer runtime and inference runtime on each architecture.
(4)~\textit{Heterogeneous rollout and scoring (\S\ref{sec:hetero-e2e}).}
\sys{} extends bitwise consistency across GPU generations: the trainer runtime
on B200 GPUs reproduces the log-probability of every token sampled by the
inference runtime on H100 GPUs.

\paragraph{Experimental setup.}
For end-to-end RL, we train Qwen3.8-27B on GSM8K (in veRL, Slime, and SkyRL) and
Qwen3.5-35B-A3B on DAPO-Math-17k (in SkyRL) for 50 steps on a single 8-H100
node. To evaluate multi-node scaling, we also train GLM-5.3-Flash and
DeepSeek-V4.1-Flash on GSM8K in SkyRL for 10 steps
across three 8-B200 nodes. For the parallelism sweep, we evaluate BF16
Qwen3.5-35B-A3B on 1--8 GH200 and B200 GPUs. For heterogeneous devices,
we generate trajectories with vLLM on four H100s and score them with Megatron
on four B200s using Qwen3.8-27B. We run each native baseline under the
identical setup and tune its configuration for native performance, including
parallelism configurations, CUDA graphs, torch.compile, Megatron fusion modes,
and Megatron recomputation.

For DeepSeek-V4.1-Flash, both runs use FP8/FP4 rollout weights.
SkyRL's native Megatron backend supports only BF16 training, while
\sys{} reuses its low-bit rollout kernels for trainer forward passes.
In addition, vLLM~v0.33 does not support \texttt{torch.compile} for
this model, whereas \sys{} uses its own fused kernels.

\subsection{Framework-Agnostic End-To-End RL}
\label{sec:e2e}
We run six workloads with and without \sys{} across veRL, Slime, and SkyRL to
show that \sys{} can integrate with any modern RL framework without
sacrificing correctness and efficiency. We evaluate each run based on two
criteria:
(1)~\textit{Log-probability agreement.} The trainer and the rollout engine
must produce identical sampled-token log-probabilities at every RL step.
(2)~\textit{End-to-end latency.} \sys{} must not slow down end-to-end
training.

\begin{figure*}[t]
\centering
\includegraphics[width=\textwidth]{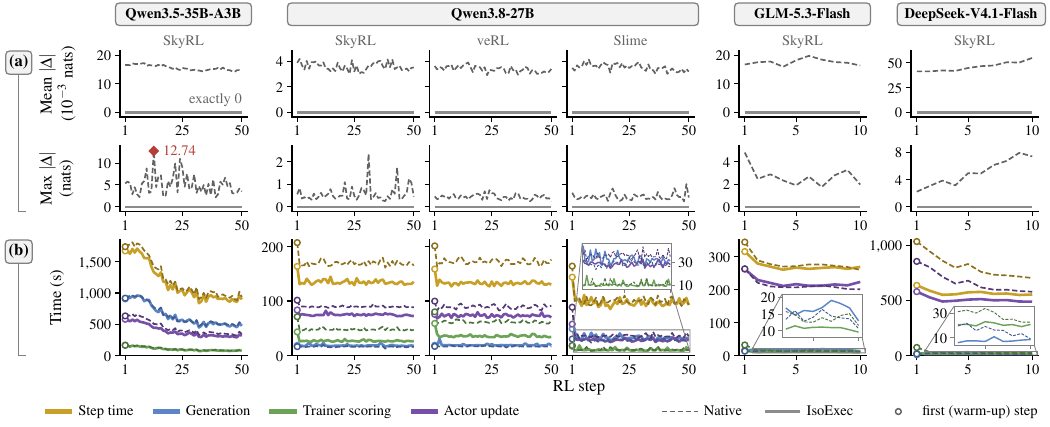}
\caption{End-to-end bitwise consistency, step time, and per-stage latency.}
\label{fig:e2e}
\end{figure*}

\paragraph{Sampled-token log-probability agreement.}
In a production RL workload, the trainer and the rollout engine differ in how
they pack requests into a batch, distribute the model across GPUs, and
partition forward calls (e.g., trainer scoring, chunked prefill, decode). We
check that the two runtimes agree on every sampled-token log-probability given
the same weights and token prefix. Figure~\ref{fig:e2e}a compares the mean and
maximum absolute difference of sampled-token log-probabilities between native
and \sys{} runs. With \sys{}, the difference is exactly zero at all 220 steps
across six workloads.
In contrast, every native step has at least one discrepancy. Thus, \sys{}
guarantees bit-identical log-probabilities regardless of execution
configurations or interleaved RL operations between forward passes (e.g.,
policy updates and weight synchronization).

\begin{figure}[t]
\centering
\includegraphics[width=\columnwidth]{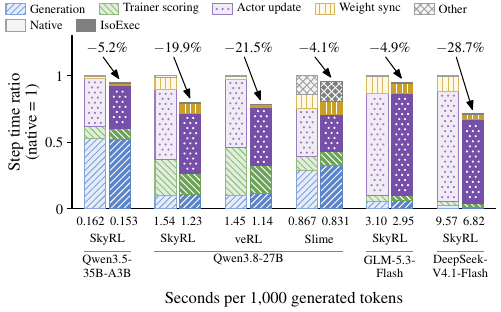}
\caption{Decomposition of latency per 1,000 generated tokens.}
\label{fig:breakdown}
\end{figure}

\paragraph{End-to-end latency.}
Figure~\ref{fig:e2e}b reports wall-clock step time and per-stage latency
across all RL training steps. \sys{} reduces end-to-end step time across all
six workloads, even against native baselines under configurations tuned for
native performance. Because these gains vary across execution stages, we break
down step time to attribute performance. Overall, \sys{} accelerates trainer
scoring and actor updates while incurring modest overhead during generation.
To account for response-length variations across runs,
Figure~\ref{fig:breakdown} shows stage latency comparison based on normalized
latency (seconds per 1,000 generated tokens), averaged across steps after
excluding step 1 for warmup.
In our DeepSeek-V4.1-Flash runs, normalized step time averaged
9.57\,s for the native baseline and 6.82\,s for \sys{} (28.7\% lower).
For Qwen3.8-27B in SkyRL, \sys{} reduces trainer
scoring time by 41.1\% and actor update time by 15.4\%, while increasing
rollout generation time by 7.7\%. To attribute these speedups and overheads
to kernel-level operations, we also replay each stage on fixed inputs and
profile execution using NVIDIA Nsight Systems (\S\ref{sec:faster-trainer}
and \S\ref{sec:gen-overhead}).

\subsubsection{Trainer Speedup Attribution}
\label{sec:faster-trainer}
The trainer speedup comes primarily from reducing non-compute overhead rather
than accelerating GPU computation. In a replayed scoring forward pass on one
B200 with two sequences per microbatch, GPU kernels take about 50\,ms on both
sides, and \sys{} reduces the pass from 145\,ms to 51\,ms mainly by removing unnecessary host-GPU synchronizations and reducing
kernel launches through operator fusion.

Removing redundant packed-sequence boundary checks reduces native Megatron's
latency to 127\,ms. Operator fusion cuts kernel launches from 2,577 to 957 per
scoring pass.

\subsubsection{Generation Overhead Attribution}
\label{sec:gen-overhead}
Generation overhead mainly comes from an extra buffer fill in cross-GPU
reduction and higher latency in the fused kernel itself.

Collective operations account for 78\% of the extra generation time per 1,000
generated tokens. In a vLLM decode replay on two H100s with 16 active requests,
all-reduce, residual add, and RMSNorm together take 1.86\,ms per step with
\sys{} and 0.83\,ms with native vLLM.

However, fixing numerics still leaves room for kernel optimization. By tuning
only the column-parallel GEMM tile shapes, \sys{} reduces the decode step time
of Qwen3.8-27B in vLLM at TP~2 on H100 by 11.1\% at 65 active requests while preserving sampled-token bitwise
consistency.

\subsection{Kernel Performance}
\label{sec:kernel-perf}
\label{sec:policy-results}
\begin{figure*}[t]
\centering
\includegraphics[width=\textwidth]{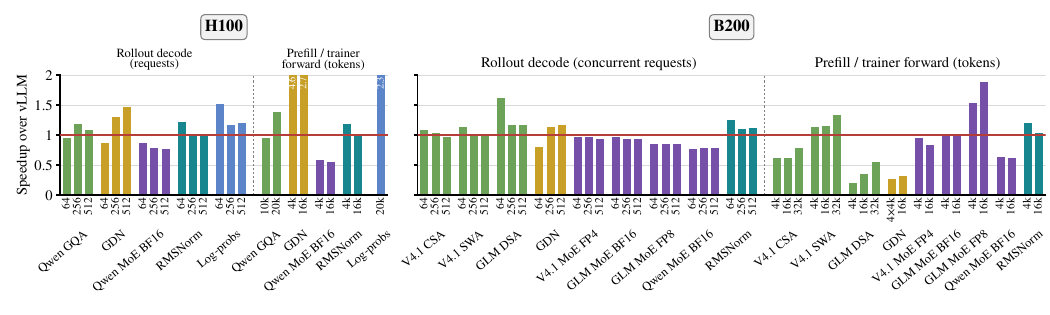}
\caption{Kernel speedup over vLLM~0.33 at RL shapes (red line: parity).
H100 runs Qwen3.5's kernels only, at 1k--10k decode context.}
\label{fig:kernel-speedup}
\end{figure*}
Figure~\ref{fig:kernel-speedup} compares our kernels with the kernels that
vLLM~0.33 calls on the same GPU, at the shapes RL training runs, using the
per-GPU shape of each model's deployment. On B200, GLM-5.3-Flash runs at TP~8,
DeepSeek-V4.1-Flash at TP~4, and Qwen3.5-35B-A3B at TP~1, with rollout decode
of 64--512 concurrent requests over a 32k context and prefill or trainer
forward over 4k--32k tokens. On H100, only Qwen3.5-35B-A3B runs (the V4.1 and
GLM-5.3 kernels have no Hopper build), at the shapes of its TP~8 rollout and
TP~4 trainer: decode contexts of 1k--10k tokens and 4k--20k tokens of prefill
or trainer forward. Every timed configuration passes the bitwise checks
of the benchmark: a CUDA-graph replay reproduces the eager output, and the
leading rows of a batch reproduce the same rows computed at a smaller batch.

\paragraph{Rollout decode.}
Attention is as fast as native or faster. V4.1's sliding-window and compressed
sparse attention run at $0.97$--$1.14\times$, and GLM-5.3's sparse attention at
$1.16$--$1.61\times$. MoE runs at $0.93$--$0.97\times$ for V4.1, with FP4
weights and FP8 activations, and for GLM-5.3 in BF16, at $0.85\times$ for
GLM-5.3 in FP8, and at $0.77$--$0.78\times$ for Qwen3.5. GDN runs at
$0.80\times$ at 64 requests and at $1.13$--$1.16\times$ at 256 and 512.
RMSNorm runs at $1.10$--$1.26\times$.
On H100, where Qwen3.5-35B-A3B rolls out at TP~8, attention runs at
$0.96$--$1.18\times$, GDN at $0.87\times$ at 64 requests and at
$1.30$--$1.47\times$ at 256 and 512, MoE at $0.77$--$0.87\times$, RMSNorm at
$0.99$--$1.22\times$, and log-probs over the vocabulary at $1.17$--$1.51\times$.

\paragraph{Prefill and trainer forward.}
GLM-5.3's FP8 MoE runs at $1.53$--$1.88\times$ and V4.1's sliding-window
attention at $1.13$--$1.33\times$. The BF16 and low-bit MoE of GLM-5.3 and
V4.1 and RMSNorm stay within $0.83$--$1.19\times$ of native. Four kernels fall
further behind: GLM-5.3's sparse attention runs at $0.19$--$0.55\times$, GDN at
$0.27$--$0.32\times$, V4.1's compressed sparse attention at
$0.61$--$0.78\times$, and Qwen3.5's MoE at $0.62$--$0.64\times$. For GLM-5.3,
vLLM does not use its sparse kernel at these lengths: under 64k tokens at TP~8
it computes dense attention with a mask. Against vLLM's sparse kernel, ours
runs at $1.00$--$1.37\times$.
On H100, GDN runs at $2.75$--$4.62\times$, attention at $0.95\times$ on a
10k-token prefill chunk and $1.38\times$ in the 20k-token trainer forward,
log-probs at $2.26\times$ in the trainer, RMSNorm at $1.02$--$1.18\times$, and
Qwen3.5's MoE at $0.56$--$0.58\times$.

\subsection{Parallelism Sweep}
\label{sec:para-sweep}
We run BF16 Qwen3.5-35B-A3B on the first GSM8K problem on GH200 and
B200. On each GPU type, single-GPU vLLM with \sys{} enabled generates
the reference response. Each other vLLM configuration generates from
the same prompt, and each Megatron configuration scores that GPU type's
reference tokens with zero optimizer updates. We compare the FP32 bit
patterns of all 248,320 vocabulary log-probabilities at every response
position.

Table~\ref{tab:bitwise-parallelism}a compares single-GPU vLLM and Megatron.
In each mode, Megatron scores the tokens generated by vLLM in that mode.
Native vLLM and Megatron differ at every response position. With \sys{},
they agree at all 830 response positions on GH200 and all 575 on B200.
Table~\ref{tab:bitwise-parallelism}b lists configurations with the same
runtime, GPU count, and parallelism settings on both GPU types.
All 22 comparisons on each GPU type match its reference bit for bit.

\begin{table}[!tb]
\centering
\footnotesize
\setlength{\tabcolsep}{2pt}
\renewcommand{\arraystretch}{1.04}
\begin{tabular*}{\columnwidth}{@{\extracolsep{\fill}}lll@{}}
\toprule
\multicolumn{3}{@{}l}{\textbf{(a) Single-GPU vLLM vs.\ single-GPU Megatron}}\\
GPU & Execution mode & Mismatched positions \\
\midrule
GH200 & Native & 606/606 (100\%) \\
 & \sys{} & 0/830 (0\%) \\
\addlinespace[1pt]
B200 & Native & 558/558 (100\%) \\
 & \sys{} & 0/575 (0\%) \\
\bottomrule
\end{tabular*}\par\smallskip

\noindent\begin{tabularx}{\columnwidth}{@{}>{\raggedright\arraybackslash}p{.22\columnwidth}>{\raggedright\arraybackslash}p{.29\columnwidth}>{\raggedright\arraybackslash}X@{}}
\toprule
\multicolumn{3}{@{}l}{\textbf{(b) 23 shared configurations on 1--8 GH200 and B200 GPUs}}\\
\addlinespace[2pt]
Runtime\newline (\#configs.) & Tested degrees & Representative configurations\\
\midrule
vLLM\newline inference\newline (7) &
\begin{tabular}[t]{@{}l@{\hspace{4pt}}l@{}}
\textbf{TP} & 1, 2, 4, 8\\
\textbf{EP} & 1, 2, 4, 8\\
\textbf{PP} & 1\\
\textbf{DP} & 1\\
\textbf{CP} & unused\\
\textbf{SP} & off
\end{tabular} &
TP2\par\smallskip
TP4+\allowbreak{}EP4\par\smallskip
TP8+\allowbreak{}EP8\\
\cmidrule(lr){1-3}
Megatron\newline trainer\newline (16) &
\begin{tabular}[t]{@{}l@{\hspace{4pt}}l@{}}
\textbf{TP} & 1, 2, 4, 8\\
\textbf{EP} & 1, 2, 4, 8\\
\textbf{PP} & 1\\
\textbf{DP} & 1, 2, 4, 8\\
\textbf{CP} & 1, 2, 4\\
\textbf{SP} & off ($\mathrm{TP}=1$)\\
 & on ($\mathrm{TP}>1$)
\end{tabular} &
EP4+\allowbreak{}CP4\par\smallskip
TP2+\allowbreak{}SP+\allowbreak{}EP2+\allowbreak{}CP2\par\smallskip
TP4+\allowbreak{}SP+\allowbreak{}EP8\\
\bottomrule
\end{tabularx}
\par\smallskip
{\raggedright\textbf{Results.} On each GPU type, all tested vLLM and Megatron
configurations produce bitwise-identical FP32 log-probabilities for all
\textbf{248,320} vocabulary entries at every response position (\textbf{830}
on GH200 and \textbf{575} on B200).\par}
\caption{Bitwise consistency across the parallelism sweeps.
All configurations run on 1--8 GH200 or B200 GPUs.}
\label{tab:bitwise-parallelism}
\end{table}

\subsection{Heterogeneous Rollout and Scoring}
\label{sec:hetero-e2e}
To evaluate cross-architecture determinism, we test whether Megatron on four
B200 GPUs can reproduce the FP32 token log-probabilities generated by vLLM on
four H100 GPUs. Using Qwen3.8-27B, vLLM samples five responses for each of 64
GSM8K prompts, recording each sampled token and its log-probability. Megatron
then scores these identical trajectories given the same model weights. Both
runtimes set TP degree of 4, with Megatron additionally enabling SP. For
efficiency, we report median throughput over three runs on identical packed
inputs.

With \sys{}, Megatron reproduces vLLM's log-probabilities bit-for-bit across
all 106,008 sampled tokens. \sys{} achieves 3,557 generated tokens/s during
rollout (\(0.88\times\) native vLLM's 4,029 tokens/s) and 47,995 input
tokens/s during scoring (\(1.93\times\) native Megatron's 24,930 tokens/s).
These results demonstrate that heterogeneous RL clusters can decouple rollout
and training across different GPU generations without compromising token-level
determinism and system efficiency.

\section{Related Work}
\label{sec:related}

\paragraph{Mitigating training-inference mismatch.}
Several works mitigate training-inference mismatch by reweighting or masking
policy updates at the token or sequence level%
~\cite{yao2025rollout,yao2025offpolicy,liu2025speedkills,lingteam2025ring1t}.
Li et al.~\cite{li2026origin} correct numerical discrepancy and policy
lag separately. Qi et al.~\cite{qi2025fp16} run both runtimes in FP16 instead
of BF16. Zhang et al.~\cite{zhang2026beyond} decay the learning rate when
response length signals instability. R3~\cite{r3} reuses the experts selected
during rollout and computes their gating weights from the trainer's router
logits. These methods leave a nonzero mismatch, while \sys{} achieves bitwise
alignment without corrections for numerical discrepancy.

\paragraph{Bitwise alignment across runtimes.}
Existing end-to-end RL systems align the trainer and rollout engine by sharing
batch-invariant kernels~\cite{he2025nondeterminism} for their forward passes%
~\cite{vllm2025bitwise,bai2026finishrl,zhong2026vexact,hu2026reinforcezero}.
To fix the output bits, the reduction order and rounding must remain
execution-invariant. For attention, VeXact~\cite{zhong2026vexact} disables
KV splitting, while SGLang's deterministic FlashInfer backend%
~\cite{sglang2025deterministic} fixes the KV split size and aligns chunked
prefill to those splits. Detent~\cite{xin2026detent} fixes batch-dependent
choices for kernel selection and reuses the serving kernels in the trainer.
For Gated DeltaNet, XoRL~\cite{panda2026mismatch,together2026xorl} aligns
SGLang decode with the trainer's 64-token chunk arithmetic and partitions CP
sequences strictly along chunk boundaries. For TP, TBIK~\cite{zhang2026tbik}
supports varying TP degrees by enforcing a fixed full binary-tree reduction
across both local GEMMs and All-Reduce. Microsoft AI~\cite{mai2026rlinfra}
removes the cross-GPU reduction by replicating the attention output-projection
weights on every GPU. Under EP, RL-Kernel~\cite{rlkernel2026dsv4} combines
each token's routed expert outputs in a fixed slot order on DeepSeek-V4-Flash.
In \sys{}, a scheduling policy derives each region's compute schedule, which
fixes the reduction order and rounding for each output. This allows the
trainer and rollout engine to use its optimal parallelism configurations and
kernel scheduling.

\paragraph{Hardware arithmetic and heterogeneous devices.}
Even a fixed reduction order does not guarantee bitwise agreement across
generations and vendors~\cite{fuadi2026crossvendor}. Tensor cores add a fixed
number of products in one pass and truncate the sum to a hardware-specific
width~\cite{xie2025fprev,mmasim2025,khattak2026tensorcores}. Prior work
achieves cross-device agreement by avoiding tensor cores or narrow formats.
RepDL~\cite{repdl2025} enforces a fixed reduction order with IEEE-754
rounding. Cooper et al.~\cite{crossarch2026} run the FP32 fused multiply-add
(FMA) on CUDA cores. For MXFP4, CertiSum~\cite{rhyner2026certisum} certifies
whether a native dot product is already exact and recomputes only uncertified
outputs. \sys{} keeps native BF16 tensor-core instructions%
~\cite{mmasim2025,khattak2026tensorcores} and demonstrates a shared schedule
is sufficient for bitwise alignment (\S\ref{sec:hetero-e2e}).

\paragraph{Compiler schedules.}
Halide and TVM separate the algorithm from its compute schedule%
~\cite{ragankelley2013halide,tvm2018}, but schedule primitives such as
\texttt{rfactor}~\cite{suriana2017parallel} can regroup a reduction, thereby
altering the output bits. Yang et al.~\cite{taming2026} separate GEMM kernel
parameters that fix the reduction tree (e.g., split-K factor) from those that
affect only speed. \sys{} applies a similar separation at the model level: a
compute schedule fixes the reduction and rounding for each output, while each
kernel is free to choose its optimal scheduling parameters.

\section{Conclusion}
\label{sec:conclusion}

Training-inference mismatch in RL post-training arises because runtimes
choose compute schedules for performance alone and overlook numerics.
\sys{} makes numerics a first-class constraint of compute scheduling: a
model declares its numerical requirements as contracts, any schedule that
satisfies them yields the same bits in every execution, and the choice
among these schedules is left to performance. Bitwise reproducibility
thus becomes a property that ML systems can be designed and optimized
for, rather than one obtained by restricting how they run.

\section*{Acknowledgement}
We thank Anyscale and Professor Jeff Huang of Texas A\&M University for their
support and Texas A\&M High Performance Research Computing for computing
resources. Through ACCESS allocation CIS261824~\cite{boerner2023access}
(NSF grants 2138259, 2138286, 2138307, 2137603, 2138296), we used NCSA's
Delta and DeltaAI (State of Illinois and NSF awards \mbox{OAC-2005572} and
\mbox{OAC-2320345}), PSC's \mbox{Bridges-2}~\cite{brown2021bridges2} and
Ocean, and Stampede3 at the Texas Advanced Computing Center (TACC) at The
University of Texas at Austin.
\par

{\raggedright\linespread{0.97}\selectfont
}
\end{document}